\documentclass[10pt,twocolumn,letterpaper]{article}

\usepackage{amsmath}
\usepackage{amssymb}
\usepackage{cvpr}

\usepackage{dsfont}
\usepackage{float}
\usepackage{placeins}
\newcommand{\R}{\mathbb{R}}
\newcommand{\ours}{\textsc{SeeShift}}
\renewcommand{\paragraph}[1]{\noindent\textbf{#1}}

\definecolor{cvprblue}{rgb}{0.21,0.49,0.74}
\usepackage[pagebackref,breaklinks,colorlinks,allcolors=cvprblue]{hyperref}

\def\confName{CVPR}
\def\confYear{2027}

\title{Explanations or Attacks? Beyond Adversarial Edits in Visual Counterfactual Explanations}

\author{Jan Mas\l{}owski$^{1,2}$ \qquad M\'ario A.\,T.\ Figueiredo$^{3,4}$ \qquad Marek \'Smieja$^{1}$\\[6pt]
{\small $^{1}$Faculty of Mathematics and Computer Science, Jagiellonian University, Krak\'ow, Poland}\\
{\small $^{2}$Doctoral School of Exact and Natural Sciences, Jagiellonian University, Krak\'ow, Poland}\\
{\small $^{3}$Instituto de Telecomunica\c{c}\~oes, ELLIS Unit Lisbon \quad $^{4}$Instituto Superior T\'ecnico, Lisbon, Portugal}
}

\begin{document}
\maketitle

\begin{abstract}
    Counterfactual explanations and adversarial examples address a similar question: what is the smallest change to an input that flips a classifier’s decision? However, a key difference is that a useful explanation must convey a meaningful change recognizable beyond the explained classifier; otherwise, even a visually plausible counterfactual may be little more than an adversarial perturbation. To check if a counterfactual behaves like an adversarial edit, we introduce an evaluation protocol based on simple diagnostics, independent oracles, and robustness to image transformations, including diffusion purification. Our analysis shows that several state-of-the-art counterfactual methods behave more like adversarial attacks than useful explanations. We address this problem by proposing \ours{}, a method that learns to shift the semantic latent code of a diffusion autoencoder without directly optimizing pixels based on classifier gradients. The resulting edit is transferred to the original image as a localized residual, preserving content outside the edited region. Experiments on human (CelebA-HQ) and animal (AFHQ) faces, and on chest radiographs (NIH ChestX-ray14) show that \ours{} achieves higher oracle validity and robustness to image transformations than competing methods, while maintaining visual similarity to the input images. A blinded study with physicians further shows that \ours{} depicts the intended clinical changes more frequently and is preferred over competing explanations. Our findings demonstrate that classifier flips and pixel proximity alone are insufficient to establish the explanatory value of a counterfactual.
\end{abstract}

\section{Introduction}
\label{sec:intro}

\begin{figure}[t]
  \centering
  \includegraphics[width=\columnwidth]{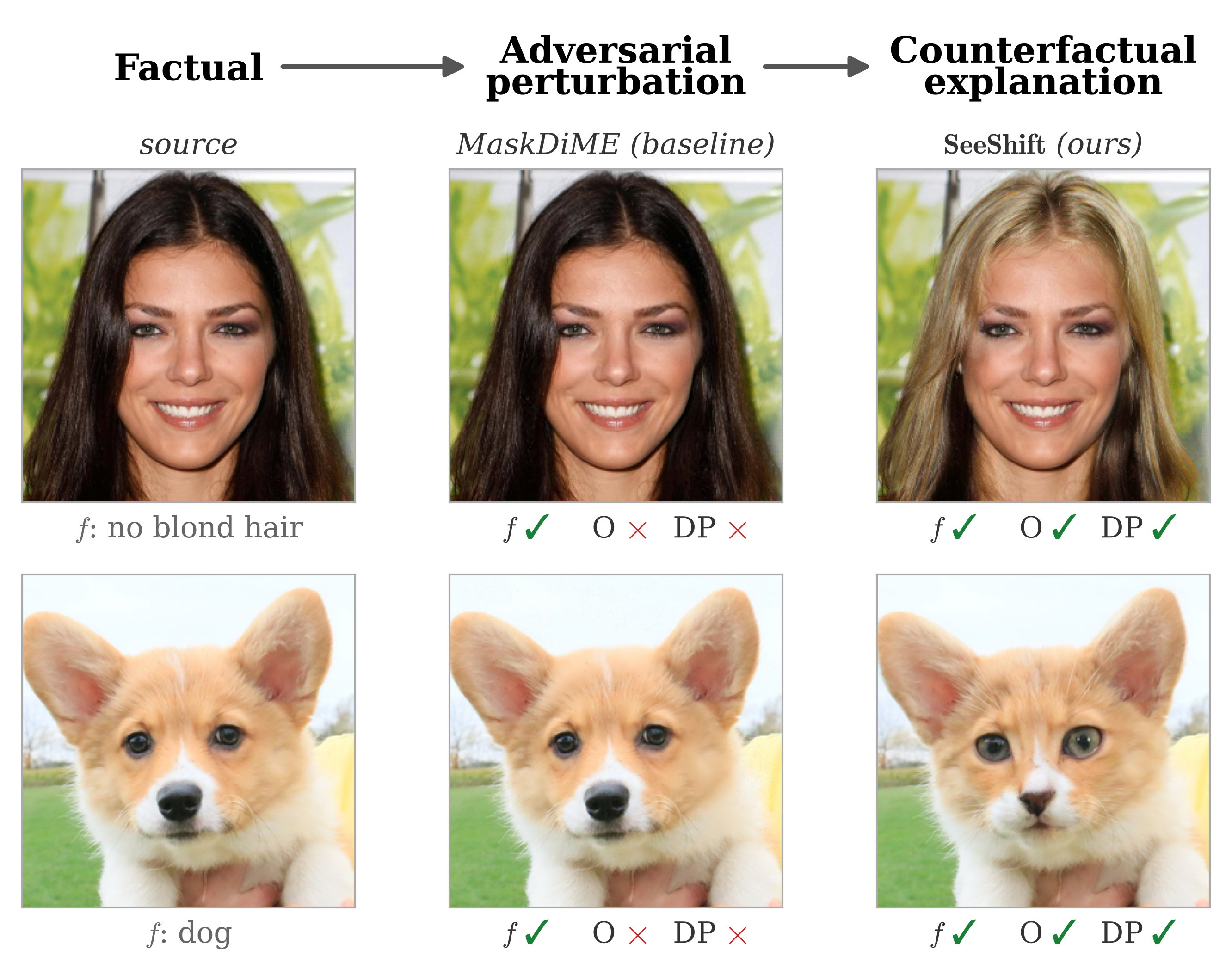}
  \caption{\textbf{Explanation or attack?} A counterfactual of a pixel-gradient baseline
  flips the explained classifier ($f$\,\checkmark) but is confirmed neither by an
  independent oracle (O) nor after diffusion purification (DP), whereas \ours{} passes all
  three tests. A flip of $f$ alone does not separate an explanation from an attack.}
  \label{fig:teaser}
\end{figure}

Counterfactual explanations address the following question ~\cite{wachter2017counterfactual,
verma2020survey,guidotti2022survey}: \emph{what is the smallest change to the
input that changes the classifier's decision?} This question, however, closely resembles that of
generating adversarial examples. Both aim to change a prediction while limiting the
modification of the input~\cite{szegedy2014intriguing,goodfellow2015explaining,
freiesleben2022intriguing,pawelczyk2022exploring,browne2020semantics}. What distinguishes
them is the nature of the change: while a counterfactual edit should yield a semantic change
in the image that an observer can recognise, such as a change in hair colour or the
removal of a finding from a chest radiograph, an adversarial attack should be barely (if at all) recognisable (Fig.~\ref{fig:teaser}). Standard validity,
proximity, and plausibility metrics are insufficient to establish this distinction.
Validity assesses whether the explained classifier changes its prediction, proximity
measures how closely the edited image resembles the original one, and plausibility verifies that
the edited image looks like an image from the data distribution. An adversarial
perturbation can satisfy all three criteria without providing a recognisable explanation.

\begin{figure}[t]
  \centering
  \includegraphics[width=\columnwidth]{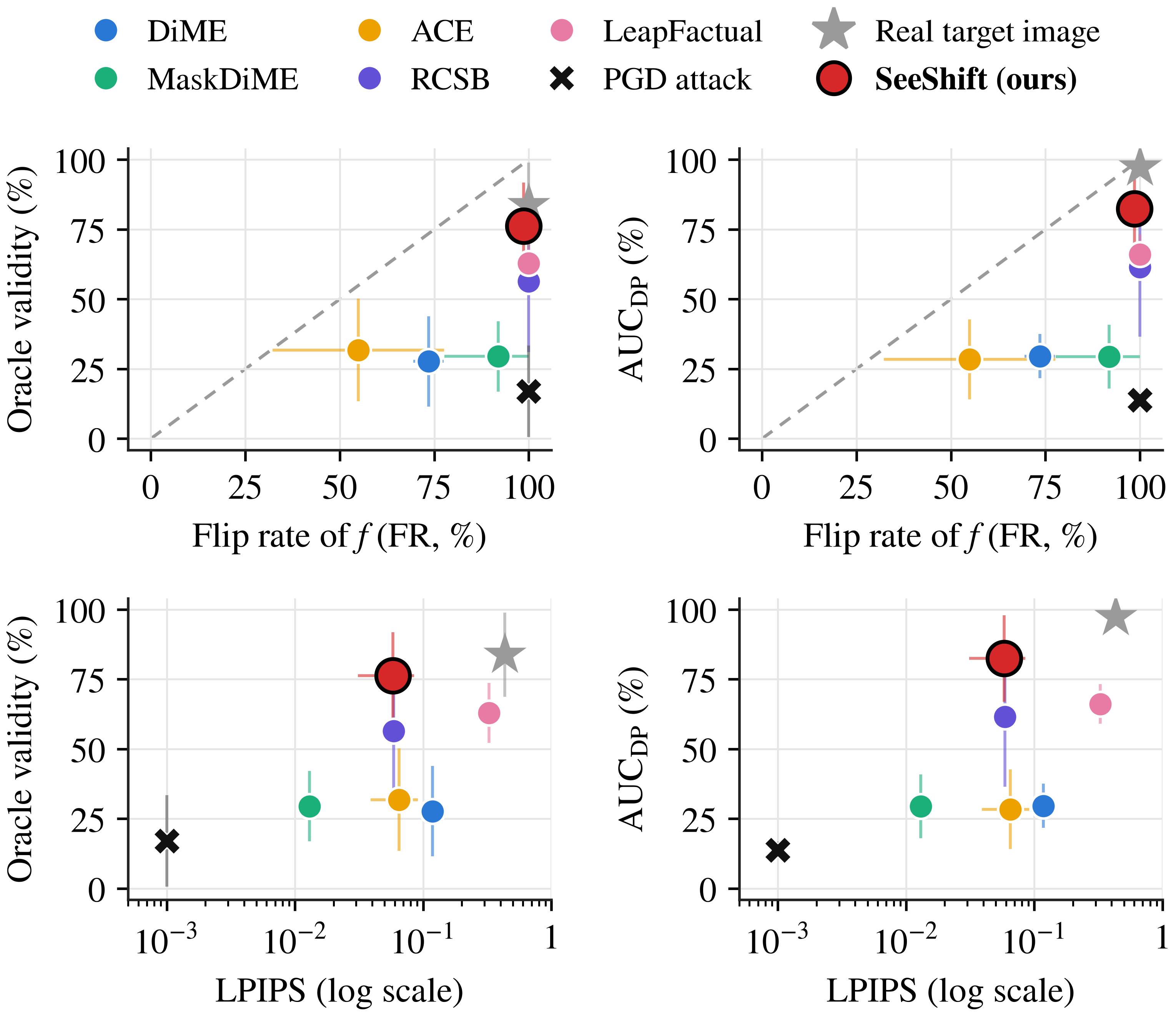}
  \caption{\textbf{Flipping the classifier is not enough.} All methods flip the explained
  classifier $f$ on most images, yet an independent oracle (left) confirms their
  counterfactuals and diffusion purification (right) leaves them valid far less often than
  real images of the target class. The closest counterfactuals (bottom) behave most like a
  PGD attack, and \ours{} comes closest to real images. We report means and standard deviations over tasks on CelebA-HQ.}
  \label{fig:cfaa_proximity}
\end{figure}

Our first contribution in this work is an evaluation protocol, built on two tests, that helps to distinguish meaningful visual counterfactual explanations from adversarial edits. First, the change must be
recognised by an independent oracle, \textit{e.g.},\ a classifier that does not participate in generating the counterfactual. Second, the counterfactual must stay valid under common image
transformations, such as JPEG compression, blur, and diffusion
purification~\cite{nie2022diffpure}, which typically remove small adversarial perturbations but keep the content
of the image. Both tests are contextualised using the PGD (projected gradient descent) attack~\cite{madry2018towards} on
the explained classifier and real images of the target class. Applied to five
state-of-the-art methods, the protocol shows that many of their counterfactuals behave
like adversarial examples (Fig.~\ref{fig:cfaa_proximity}). On CelebA-HQ, the oracle
confirms fewer than a third of the counterfactuals of DiME~\cite{jeanneret2022dime}, MaskDiME~\cite{maskdime}, and ACE~\cite{jeanneret2023ace}, and on
average fewer than 30\% of them remain valid after diffusion purification. This shows
they are much closer to the attack than to real images of the target class. The closest
counterfactuals are also among the least valid ones, so rewarding proximity favours
precisely the edits that behave like attacks.

We attribute the behaviour described in the previous paragraph to the way current methods seek a counterfactual. DiME, ACE, MaskDiME and
RCSB~\cite{rcsb} steer the pixels of each image with the gradient of the explained
classifier, at many steps of a diffusion sampling chain or of an attack. The generative
prior makes the result look realistic, but it does not make the change meaningful.

\begin{figure*}[t]
  \centering
  \includegraphics[width=0.8\textwidth]{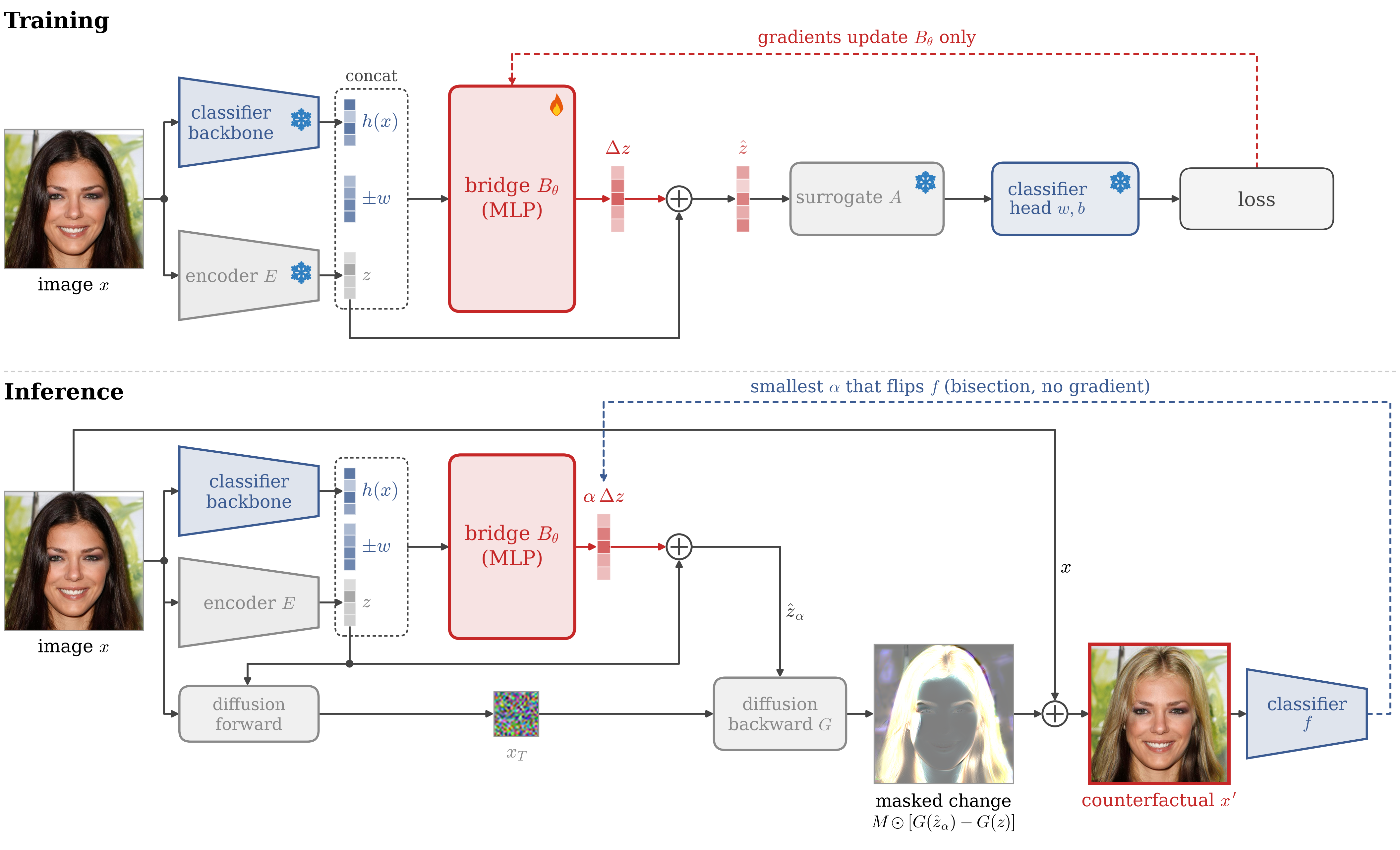}
  \caption{\textbf{Overview of \ours{}.} \textbf{Training (top).} The bridge $B_\theta$,
  the only trained component, maps the semantic code $z$, the classifier
  representation $h(x)$ and the class direction $s\,w$ to an edit $\Delta z$, which is scored
  through a frozen latent surrogate $A$ and the head of $f$ (blue) without rendering pixels.
  \textbf{Inference (bottom).} The edited code is decoded, only its masked difference is added
  to the real image, and bisection finds the smallest strength $\alpha^\star$ that flips $f$.
  The classifier is never differentiated with respect to pixels.}
  \label{fig:method}
\end{figure*}

Our second contribution is \ours{}, which addresses this weakness by not optimizing pixels using the classifier gradient. A small bridge network, trained once per classifier, without labels, learns
to shift the semantic code of a diffusion autoencoder~\cite{preechakul2022diffae} across
the decision boundary (Fig.~\ref{fig:method}). Training takes place entirely in this
latent space, where a frozen classifier surrogate scores the edited code without
rendering pixels. At inference, one forward pass of the bridge gives the edit, which
is transferred to the real image as a masked residual, so every pixel outside the edited
region comes from the original. The classifier is only queried to find the lowest edit
strength that changes its decision.

Experiments on human faces (CelebA-HQ), animal faces (AFHQ), and chest radiographs
(NIH ChestX-ray14) show that \ours{} produces counterfactuals that differ
substantially from the adversarial reference. Across all three datasets, \ours{}
achieves the highest independent oracle validity and robustness to image transformations
among the counterfactual methods evaluated. These gains are accompanied by favourable
results on image quality and proximity. On CelebA-HQ, \ours{} achieves the lowest CMMD and
an LPIPS comparable to ACE and RCSB. A blinded study with physicians further shows that
its chest X-ray counterfactuals depict the requested clinical changes more frequently and are
preferred over competing explanations. This evaluation supports the automatic findings
with judgements of whether the edits are recognisable, anatomically appropriate, and
consistent with the original patient.

In summary, our contributions are:
\begin{itemize}
  \item An evaluation protocol combining independent oracles, transformation robustness,
        and adversarial and real-image references, together with an empirical analysis
        showing that several current counterfactual methods yield adversarial, rather than explanatory examples.
  \item \ours{}, a new amortised counterfactual generator that learns semantic latent edits
        and transfers them to the original image as localised residuals, without
        per-image gradient-based optimisation.
  \item A comparative evaluation on three natural and medical image benchmarks,
        demonstrating improved oracle validity and transformation robustness, while
        examining the trade-offs with realism and proximity.
  \item A blinded physician study assessing whether counterfactuals achieve the
        requested clinical changes, place them in the appropriate anatomical regions, and
 preserve patient identity.
\end{itemize}

\section{Visual counterfactuals or adversarial examples?}
\label{sec:cfaa}

A counterfactual explanation and an adversarial example both change the decision of the
explained classifier with a small modification of the input, but only the former makes a
change that is recognised \emph{beyond} that classifier. In this section, we ask where
current methods fall between the two. We study DiME, MaskDiME, ACE, RCSB and LeapFactual~\cite{leapfactual}
on CelebA-HQ, the benchmark on which most of them were introduced. We calibrate their results using two references computed for the same source images, a \emph{PGD
attack}~\cite{madry2018towards} on the explained classifier, stopped as soon as the
decision flips, and the \emph{nearest real image of the target class}. Both references
change the decision of the explained classifier by construction, but only the real image
does so through a genuine change of the class.

Our evaluation protocol tests whether a
change is recognised beyond the explained classifier in three ways: (i) with an independent oracle, (ii) after diffusion purification~\cite{nie2022diffpure}, and (iii) under other common image
transformations (JPEG compression, blur, noise and rescaling). Fig.~\ref{fig:cfaa_proximity} places every method, including
our \ours{} (Sec.~\ref{sec:method}), on the first two metrics against the flip rate of the
explained classifier (top) and against its distance to the input (bottom). The results for other transformations and datasets are presented in Appendix. Sample qualitative results are visible in \Cref{fig:qualitative} and in Appendix.
These tests are diagnostics, not a defence. We do not assume that a counterfactual method
is adversarial by design, nor do we claim to detect attacks crafted to evade the tests.
They flag counterfactuals that, despite the intent of the method, change the decision
through small non-semantic perturbations, as the PGD reference does.

\paragraph{Current counterfactuals often behave like attacks.}
Every method flips the explained classifier on most images (FR from 55\% to 100\%), but
independent oracles (Sec.~\ref{sec:experiments}) confirm far fewer of its counterfactuals
than of real target images (Fig.~\ref{fig:cfaa_proximity}, top-left). For DiME, MaskDiME and ACE they confirm less than a
third, not far above the attack, so many of their counterfactuals convince only the
classifier they were optimised against. RCSB and LeapFactual both flip the classifier on
every image, yet the oracles confirm only 56\% and 63\% of their counterfactuals.

A real change of the class typically survives when the image is noised and denoised
again, whereas a small adversarial perturbation usually does not. Diffusion purification~\cite{nie2022diffpure} leaves real target
images valid and invalidates almost every attack (Fig.~\ref{fig:cfaa_proximity}, top-right).
For DiME, MaskDiME and ACE, fewer than 30\% of the counterfactuals remain valid under it,
closer to the attack than to real images, although purification uses the very DDPM that
serves as their generative prior. Even the most robust baselines, RCSB and LeapFactual,
reach only about two thirds.

Standard evaluation rewards counterfactuals that stay close to the input, yet in the bottom
row of Fig.~\ref{fig:cfaa_proximity} the closest changes tend to be the least valid.
MaskDiME, for example, stays closest to the input but is among the least valid methods,
whereas LeapFactual makes the largest changes and is the most valid baseline. Across the
baselines,
validity tends to \emph{increase} with the distance to the source on both measures,
so ranking them by proximity tends to favour the least valid
ones. \ours{} departs from this trend, as it is as close to the input as RCSB and ACE but
more valid than any baseline.

\paragraph{Implications.}
A counterfactual that convinces only the explained classifier, and only in the exact
pixels it was produced in, is closer to an adversarial example than to an
explanation, even if it looks realistic. This has two consequences, one for evaluation and
one for generation. For evaluation, validity should be checked by tests that a near-boundary
adversarial edit fails, for instance an independent oracle or
diffusion purification. Proximity, plausibility, and other metrics, in turn,
should be measured only on counterfactuals that flip the classifier and are confirmed by an
independent oracle, since otherwise they
reward changes too small to be recognized beyond the classifier. The
robustness to transformations is reported as a separate auxiliary measure. We adopt this protocol in Section~\ref{sec:experiments} (Appendix contains analogical results without this filtering). For generation, these findings motivate learning edits in a semantic latent space and explicitly controlling their strength. \ours{} combines this approach with a decision margin and localised residual transfer, which we present next.

\section{\ours{}}
\label{sec:method}

\begin{figure*}[t]
  \centering
  \includegraphics[width=0.84\textwidth]{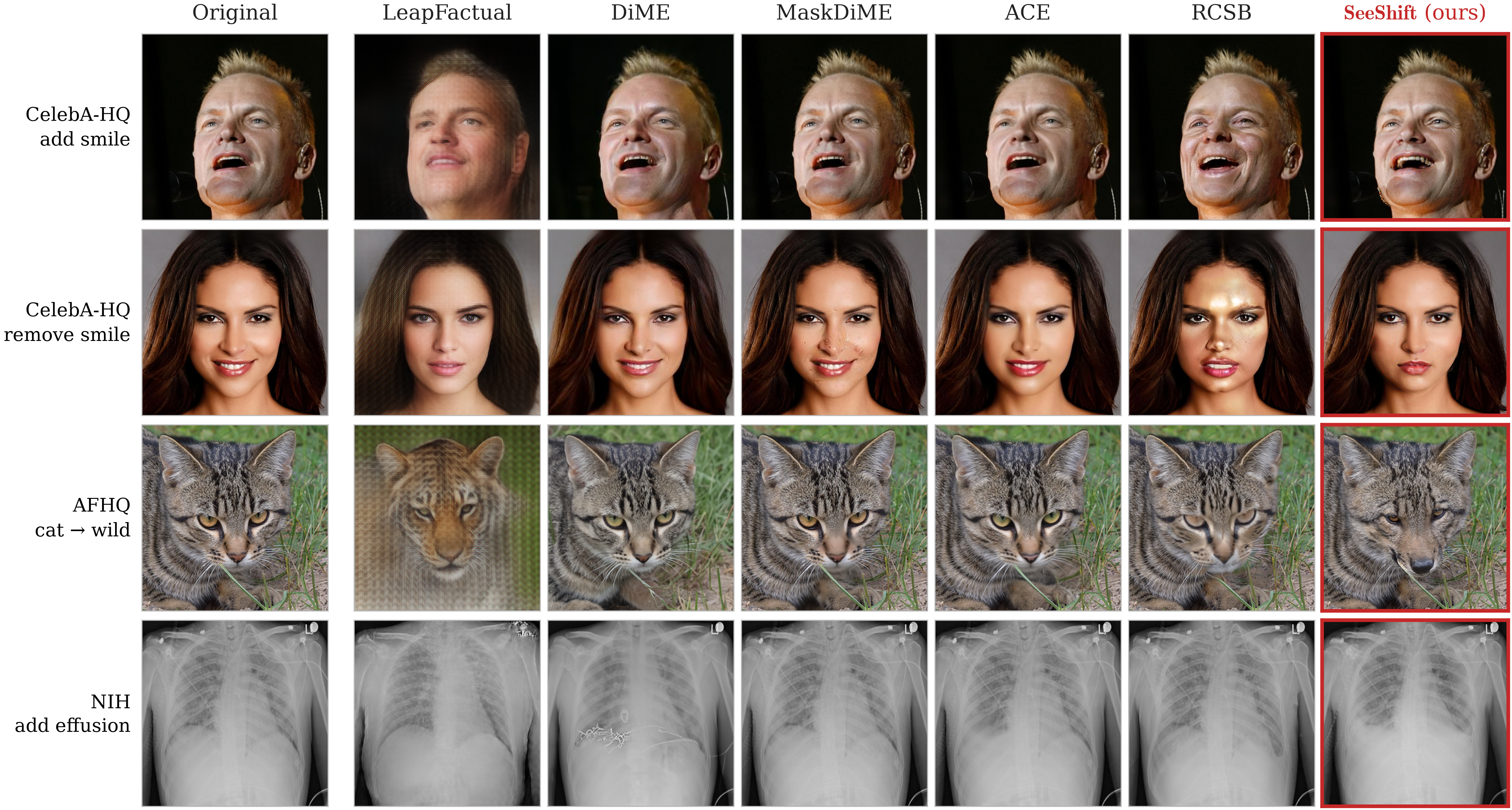}
  \caption{\textbf{Qualitative comparison.} Counterfactuals of all methods for the same
  classifier and input, with a chest X-ray from the physician study in the bottom row. The
  baselines leave the image almost unchanged, add artefacts or re-render it, while \ours{}
  makes a localised, visible change.}
  \label{fig:qualitative}
\end{figure*}

Let $f:\mathcal{X}\to\R$ be the binary classifier we want to explain, written as
$f(x)=w^\top h(x)+b$, where $h(x)$ is the penultimate
representation (backbone) and $w^\top h + b$ denotes its linear head.
For an input $x$ classified as $y=\mathds{1}[f(x)>0]$ we look for an image $x'$ that
(i) is classified as the opposite class $\bar y$, (ii) differs from $x$ as little as
possible, and (iii) stays on the image manifold.

\paragraph{Overview.} Instead of optimising the pixels of every image with classifier gradients, \ours{}
\emph{learns} how to change the classifier's decision, once per classifier, in the
semantic latent space of a generative autoencoder (Fig.~\ref{fig:method}). It has three
parts: (i) a frozen \emph{encoder-decoder} that maps an image to a semantic code $z$ and back, (ii)
the frozen \emph{explained classifier} $f$, and (iii) a small \emph{bridge network} $B_\theta$,
the only trained component. The bridge network reads the code $z$, the classifier representation
$h(x)$ and the requested direction, and outputs an edit $\Delta z$ of the code.
\emph{Training} teaches the bridge to produce edits that shift $f$ across its decision
boundary while keeping the code close to the original and on the data manifold. It uses
only unlabelled images and the classifier itself. At \emph{inference} a counterfactual
costs one forward pass of the bridge. The edited code is then decoded, only the change it
makes is transferred to the real image, and the strength of the edit is set to the smallest
value that changes the decision of $f$. The classifier is never differentiated with
respect to pixels, so the change is not a pixel-level adversarial perturbation of the input.
The rest of this section describes the parts in turn.

\paragraph{Semantic latent space.}
We need an autoencoder whose code $z=E(x)$ describes the content of the image and whose
decoder can re-render the image after $z$ is changed, while keeping everything $z$ does
not describe. We write $\mathcal{G}(z;x)$ for decoding $z$ with the
image-specific details of $x$, so that $\mathcal{G}(E(x);x)\approx x$.
We implement this with a Diffusion Autoencoder (DiffAE)~\cite{preechakul2022diffae}. Its semantic
code serves as $z$, and the details of $x$ (background, texture, noise) are held by a
stochastic code $x_T$ obtained by DDIM inversion of $x$ conditioned on $z$. Accordingly,
$\mathcal{G}(z;x)$ decodes the pair $(x_T,z)$. Keeping $x_T$ fixed and changing only $z$ yields
edits that preserve everything the semantic code does not describe.

\paragraph{Bridge network.}
The bridge maps the code of an image to an additive edit,
\begin{equation}
  \hat z = z + \Delta z,\qquad \Delta z = B_\theta\big(z,\,h(x),\,a\big),
\end{equation}
where $a$ encodes the requested change. The bridge $B_\theta$ is a small residual MLP applied to the
concatenation $[\,z,\,h(x),\,a\,]$. The request is derived from the explained model
itself, $a=a_s=\mathrm{MLP}\big(s\cdot w/\lVert w\rVert\big)$ with $s=+1$ for adding and
$s=-1$ for removing the class, i.e.\ the bridge is given the exact direction in which
the logit of $f$ grows. This MLP is part of $B_\theta$ and is trained with it. The requested direction $s$ is taken from the prediction of $f$
on $x$, not from dataset labels, so training needs no annotations and no paired data.
The output layer is initialised to zero, so the untrained bridge makes no edit and every
non-zero $\Delta z$ must be paid for by the objective below. One bridge is trained per
classifier and serves both directions.

\paragraph{Training objective.}
Ideally the edit would be scored by the classifier on the decoded image,
$f(\mathcal{G}(\hat z;x))$. Back-propagating through the multi-step diffusion decoder at
every training step is, however, prohibitively expensive, so we replace this
composition with a \emph{latent surrogate} $A_\phi$. It is a network trained beforehand to
regress the classifier representation from the code, $A_\phi(E(x))\approx h(x)$, and
then frozen. Applying the linear head of $f$ to its output gives
$\tilde f(\hat z)=w^\top A_\phi(\hat z)+b$, which estimates the decision of $f$ on the
edited image without rendering it. This serves as a computational shortcut used in training, since in the inference the validity is always checked again with $f$ itself on the rendered image. Two more surrogates, trained with other seeds, only monitor whether the bridge
exploits the weaknesses of the first one.

The bridge minimises the loss:
\begin{equation}
\label{eq:loss}
\begin{aligned}
\mathcal{L}={}&
\underbrace{\mathcal{L}_{\mathrm{cf}}}_{\text{validity}}
+\lambda_{\mathrm{n}}\underbrace{\lVert\Delta z\rVert_2}_{\text{proximity}}
+\lambda_{\mathrm{p}}\underbrace{\big[R(\hat z)-R(z)\big]_+}_{\text{plausibility}}\\
&+\lambda_{\mathrm{c}}\underbrace{\mathcal{L}_{\mathrm{cyc}}}_{\text{consistency}}
+\lambda_{0}\underbrace{\lVert B_\theta(z,h,\mathbf{0})\rVert_2}_{\text{null action}} .
\end{aligned}
\end{equation}
\begin{itemize}
  \item \textbf{Validity with margin.}
  $\mathcal{L}_{\mathrm{cf}}=\mathrm{BCE}\big(\tilde f(\hat z)-s\,\mu,\;\mathds{1}[s>0]\big)$.
  The shift by $\mu$ rewards the edit only once the logit is beyond the decision
  boundary by a training margin $\mu$, so that the counterfactual crosses the boundary
  with slack rather than barely touching it.
  \item \textbf{Proximity.} An $\ell_2$ penalty on the latent edit. We found that image
  distortion is governed by the norm of $\Delta z$ rather than its direction, and that an
  $\ell_1$/group sparsity penalty is ineffective in this space.
  \item \textbf{Plausibility.} $R(\cdot)$ is the flow-matching loss of an unconditional
  flow prior $v_\psi$ trained on real codes $z$,
  $R(z)=\mathbb{E}_{t,\varepsilon}\lVert v_\psi((1-t)\varepsilon+tz,t)-(z-\varepsilon)\rVert^2$.
  We penalise only the \emph{increase} relative to the source, $[R(\hat z)-R(z)]_+$
  (same $t,\varepsilon$ for both terms), because an absolute prior would reward moving
  towards the dataset mean.
  \item \textbf{Cycle consistency.} Undoing the edit should return to the source, which we
  enforce with $\mathcal{L}_{\mathrm{cyc}}=
  \lVert B_\theta(\hat z,A_\phi(\hat z),a_{-s})+\hat z-z\rVert^2$, where $a_{-s}$ is the
  opposite request. The reverse pass receives the representation of the
  edited code, $A_\phi(\hat z)$, not $h(x)$, so the bridge cannot learn a shortcut.
  \item \textbf{Null action.} With an empty request, $a=\mathbf{0}$, the bridge must output
  $\Delta z=0$.
\end{itemize}
Since all terms live in the latent space, the bridge is trained on cached pairs
$(h(x),E(x))$ of the training images. Architectures and hyper-parameters are given in
Appendix.

\paragraph{From latent edit to counterfactual image.}
At inference the edit is applied with a strength $\alpha$ as $z_\alpha=z+\alpha\Delta z$.
Rendering $\mathcal{G}(z_\alpha;x)$ directly would carry the reconstruction error of the
generator into the counterfactual and would also spread small, imperceptible changes
over the entire image. We therefore transfer only the \emph{difference} the edit makes to
the generator output and add it to the original image,
\begin{equation}
\label{eq:residual}
  x'_\alpha = \mathrm{clip}\Big(x + M\odot\big[\mathcal{G}(z_\alpha;x)-\mathcal{G}(z;x)\big]\Big).
\end{equation}
In consequence, a zero edit returns exactly $x$, and every pixel the edit does not touch comes from the
real image rather than from a reconstruction.

The mask $M\in[0,1]^{H\times W}$ is not provided externally (no segmentation, no
classifier saliency) but read from the edit itself, in the spirit of
DiffEdit~\cite{couairon2023diffedit}. Let $d=G_\sigma *
\tfrac13\sum_c\lvert\mathcal{G}(z+\Delta z;x)-\mathcal{G}(z;x)\rvert_c$ denote
the channel-averaged absolute difference at full strength ($\alpha=1$), blurred with a
Gaussian of width $\sigma$. We set
\begin{equation}
\label{eq:mask}
  M=\Big(\mathrm{clip}_{[0,1]}\frac{d}{\kappa\,q(d)}\Big)^{\gamma},
\end{equation}
where $q(d)$ is a high per-image percentile of $d$ and $\kappa$ scales this threshold,
so a smaller $\kappa$ lets more of the edit through. Strong, localised changes receive
$M\approx1$, while weak diffuse shifts are suppressed by the power $\gamma$.
The mask is continuous (no hard threshold), computed once per image and kept fixed
while $\alpha$ is searched.

\begin{table*}[t!]
\centering
\caption{\textbf{Comparison on three benchmarks, oracle-confirmed counterfactuals.} Mean $\pm$ std over the tasks of each dataset, each task averaged over both directions. FR: share of counterfactuals that flip the explained classifier. COUT, LPIPS and CMMD are computed only on counterfactuals that flip the classifier \emph{and} are confirmed by the oracle (``--'': fewer than 10 such counterfactuals; \dag: some tasks skipped for that reason). FR, Oracle and AUCs over all counterfactuals, in \%; CMMD$\times10^3$ (definitions in the Appendix). Reference rows give the nearest real image of the target class and a PGD attack. \textbf{Best} and \underline{second-best} per dataset, references and \dag{} cells excluded.}
\label{tab:main}
\footnotesize
\setlength{\tabcolsep}{3pt}
\begin{tabular}{lccccccc}
\toprule
 & \multicolumn{2}{c}{\textit{Explained classifier}} & \multicolumn{3}{c}{\textit{Beyond the explained classifier}} & \multicolumn{2}{c}{\textit{Proximity and realism}} \\
\cmidrule(lr){2-3}\cmidrule(lr){4-6}\cmidrule(lr){7-8}
\textbf{Method} & \textbf{FR $\uparrow$} & \textbf{COUT $\uparrow$} & \textbf{Oracle $\uparrow$} & \textbf{AUC$_\mathrm{rob}$ $\uparrow$} & \textbf{AUC$_\mathrm{DP}$ $\uparrow$} & \textbf{LPIPS $\downarrow$} & \textbf{CMMD $\downarrow$} \\
\midrule
\multicolumn{8}{c}{\textit{CelebA-HQ}} \\
\midrule
\textit{Nearest real target image (ref.)} & 100.0 $\pm$ 0.0 & 0.255 $\pm$ 0.072 & 83.8 $\pm$ 15.1 & 96.9 $\pm$ 1.9 & 97.3 $\pm$ 1.8 & 0.432 $\pm$ 0.017 & 0.576 $\pm$ 0.233 \\
\textit{PGD attack (ref.)} & 100.0 $\pm$ 0.0 & $-$0.070 $\pm$ 0.101$^\dag$ & 17.0 $\pm$ 16.4 & 20.3 $\pm$ 5.1 & 13.8 $\pm$ 2.9 & 0.000 $\pm$ 0.000$^\dag$ & $-$0.151 $\pm$ 0.058$^\dag$ \\
\midrule
DiME & 73.5 $\pm$ 4.0 & 0.520 $\pm$ 0.184 & 27.7 $\pm$ 16.2 & 46.2 $\pm$ 8.8 & 29.6 $\pm$ 7.9 & 0.118 $\pm$ 0.006 & 0.600 $\pm$ 0.104 \\
MaskDiME & 91.9 $\pm$ 14.2 & \textbf{0.797 $\pm$ 0.099} & 29.5 $\pm$ 12.6 & 52.5 $\pm$ 18.2 & 29.4 $\pm$ 11.4 & \textbf{0.015 $\pm$ 0.002} & 0.645 $\pm$ 0.324 \\
ACE & 54.9 $\pm$ 22.7 & 0.580 $\pm$ 0.118 & 31.8 $\pm$ 18.4 & 43.4 $\pm$ 20.8 & 28.4 $\pm$ 14.3 & \underline{0.051 $\pm$ 0.024} & \textbf{0.439 $\pm$ 0.059} \\
RCSB & \textbf{100.0 $\pm$ 0.0} & 0.783 $\pm$ 0.077 & 56.4 $\pm$ 25.3 & \underline{83.4 $\pm$ 13.8} & 61.5 $\pm$ 25.0 & 0.060 $\pm$ 0.010 & 0.561 $\pm$ 0.212 \\
LeapFactual & \textbf{100.0 $\pm$ 0.0} & 0.270 $\pm$ 0.085 & \underline{62.9 $\pm$ 10.8} & 74.5 $\pm$ 6.8 & \underline{66.1 $\pm$ 7.1} & 0.326 $\pm$ 0.014 & 4.190 $\pm$ 0.272 \\
\ours{} & \underline{98.6 $\pm$ 0.8} & \underline{0.784 $\pm$ 0.080} & \textbf{76.2 $\pm$ 15.6} & \textbf{91.5 $\pm$ 6.5} & \textbf{82.4 $\pm$ 15.5} & 0.058 $\pm$ 0.027 & \underline{0.477 $\pm$ 0.268} \\
\midrule
\multicolumn{8}{c}{\textit{AFHQ}} \\
\midrule
\textit{Nearest real target image (ref.)} & 100.0 $\pm$ 0.0 & 0.256 $\pm$ 0.016 & 100.0 $\pm$ 0.0 & 98.3 $\pm$ 0.5 & 93.5 $\pm$ 2.1 & 0.552 $\pm$ 0.008 & 1.939 $\pm$ 0.400 \\
\textit{PGD attack (ref.)} & 100.0 $\pm$ 0.0 & -- & 0.0 $\pm$ 0.0 & 12.7 $\pm$ 1.0 & 16.6 $\pm$ 2.4 & -- & -- \\
\midrule
DiME & 5.4 $\pm$ 4.4  & -- & 0.8 $\pm$ 1.1 & 4.4 $\pm$ 2.6 & 8.3 $\pm$ 3.7 & -- & -- \\
MaskDiME & 22.2 $\pm$ 8.2 & -- & 0.3 $\pm$ 0.4 & 8.3 $\pm$ 3.0 & 9.8 $\pm$ 3.1 & -- & -- \\
ACE & 11.5 $\pm$ 6.9 & 0.584 $\pm$ 0.000$^\dag$ & 1.7 $\pm$ 2.2 & 11.7 $\pm$ 6.1 & 14.4 $\pm$ 5.9 &\textbf{ 0.072 $\pm$ 0.000$^\dag$ }& \textbf{$-$0.162 $\pm$ 0.000$^\dag$} \\
RCSB & \textbf{99.8 $\pm$ 0.0}& \textbf{0.785 $\pm$ 0.000$^\dag$} & 6.7 $\pm$ 6.6 & 50.6 $\pm$ 7.5 & 35.7 $\pm$ 7.0 & \underline{0.078 $\pm$ 0.000$^\dag$} &\underline{0.024 $\pm$ 0.000$^\dag$} \\
LeapFactual & \underline{99.6 $\pm$ 0.4} & 0.135 $\pm$ 0.025 & \underline{65.0 $\pm$ 10.6} & \underline{67.6 $\pm$ 10.1} & \underline{60.6 $\pm$ 5.9} & 0.489 $\pm$ 0.006 & 4.062 $\pm$ 0.173 \\
\ours{} & 94.3 $\pm$ 1.2 & \underline{0.649 $\pm$ 0.023} & \textbf{95.8 $\pm$ 1.3} & \textbf{91.3 $\pm$ 2.1} & \textbf{81.9 $\pm$ 4.1} & 0.198 $\pm$ 0.009 & 1.449 $\pm$ 0.228 \\
\midrule
\multicolumn{8}{c}{\textit{NIH ChestX-ray14}} \\
\midrule
\textit{Nearest real target image (ref.)} & 100.0 $\pm$ 0.0 & 0.135 $\pm$ 0.058 & 72.3 $\pm$ 6.3 & 74.0 $\pm$ 9.7 & 74.3 $\pm$ 6.1 & 0.303 $\pm$ 0.016 & 0.044 $\pm$ 0.044 \\
\textit{PGD attack (ref.)} & 100.0 $\pm$ 0.0 & $-$0.018 $\pm$ 0.054 & 25.1 $\pm$ 5.7 & 41.0 $\pm$ 1.0 & 26.9 $\pm$ 0.6 & 0.007 $\pm$ 0.001 & 0.022 $\pm$ 0.020 \\
\midrule
DiME & 93.3 $\pm$ 6.1 & 0.373 $\pm$ 0.055 & 43.0 $\pm$ 5.9 & 57.0 $\pm$ 4.8 & 44.7 $\pm$ 6.1 & 0.192 $\pm$ 0.005 & 0.678 $\pm$ 0.222 \\
MaskDiME & 56.7 $\pm$ 20.5 & 0.229 $\pm$ 0.061 & 23.0 $\pm$ 3.8 & 32.2 $\pm$ 4.5 & 22.9 $\pm$ 2.8 & \textbf{0.024 $\pm$ 0.003} & 0.155 $\pm$ 0.019 \\
ACE & 69.0 $\pm$ 21.5 & 0.389 $\pm$ 0.094 & 43.7 $\pm$ 9.6 & 62.3 $\pm$ 16.8 & 56.6 $\pm$ 14.3 & \underline{0.043 $\pm$ 0.007} & \underline{0.027 $\pm$ 0.014} \\
RCSB & \textbf{99.8 $\pm$ 0.4}  & \textbf{0.629 $\pm$ 0.033} & \underline{65.2 $\pm$ 23.4} & \underline{82.1 $\pm$ 11.4} & \underline{68.9 $\pm$ 13.7} & 0.062 $\pm$ 0.005 & \textbf{$-$0.002 $\pm$ 0.009} \\
LeapFactual & 64.2 $\pm$ 10.3 & 0.128 $\pm$ 0.026 & 44.8 $\pm$ 2.4 & 46.2 $\pm$ 4.5 & 44.1 $\pm$ 5.0 & 0.233 $\pm$ 0.055 & 0.599 $\pm$ 0.133 \\
\ours{} & \underline{95.3 $\pm$ 3.8}  & \underline{0.503 $\pm$ 0.131} & \textbf{90.4 $\pm$ 5.1} & \textbf{89.4 $\pm$ 4.8} & \textbf{93.1 $\pm$ 4.1} & 0.086 $\pm$ 0.041 & 0.041 $\pm$ 0.045 \\
\bottomrule
\end{tabular}
\end{table*}

For every image we choose the smallest strength at which the \emph{explained} classifier,
evaluated on the rendered image, is beyond the boundary by a logit margin $m$,
\begin{equation}
  \alpha^\star=\min\{\alpha\in(0,\alpha_{\max}] : s\cdot f(x'_\alpha)>m\}.
\end{equation}
It is found by bisection, which assumes the decision is monotone in $\alpha$. If even
$\alpha_{\max}$ does not flip the decision, the sample is reported as invalid. The
classifier is only queried, never differentiated.

\section{Experiments}
\label{sec:experiments}

We compare \ours{} with five generative counterfactual methods for image classifiers:
DiME~\cite{jeanneret2022dime}, MaskDiME~\cite{maskdime}, ACE~\cite{jeanneret2023ace},
RCSB~\cite{rcsb} and LeapFactual~\cite{leapfactual}, on three benchmarks spanning
natural images and medical imaging.
For every task we train a single binary classifier (ResNet-50 with a linear head), and all
methods explain this classifier on an identical images, so their results are
directly comparable. Beyond automatic metrics, the counterfactuals on chest X-rays are
assessed by physicians in a blinded study.

\paragraph{Experimental setup.}
\textbf{CelebA-HQ}~\cite{karras2018progressive} is the standard benchmark for visual
counterfactuals and is easy to interpret. We explain four attributes
(\emph{Smiling}, \emph{Eyeglasses}, \emph{Blond hair}, \emph{Mustache}) that range from
local geometric changes to colour/texture and to attributes strongly correlated with
others (\emph{Mustache}--\emph{Male}).
\textbf{AFHQ}~\cite{choi2020stargan} tests a different domain and much larger edits,
since the tasks \emph{cat$\leftrightarrow$dog}, \emph{cat$\leftrightarrow$wild} and
\emph{dog$\leftrightarrow$wild} require changing the identity of the animal rather than
a single attribute.
\textbf{NIH ChestX-ray14}~\cite{wang2017chestx} probes the medical domain, where
counterfactuals could support clinicians. We explain three pathologies
(\emph{Cardiomegaly}, \emph{Effusion}, \emph{Edema}).
All images are resized to $256\times256$. Every task is evaluated in both directions:
\emph{add} (source images predicted as the negative class) and \emph{remove}
(source predicted as positive). We use 500 test images per task and direction selected once and shared by all methods.

We follow the authors' code and recommended hyper-parameters for every baseline and
train every generative model they require on each dataset at $256\times256$:
the unconditional DDPM used as prior by DiME, MaskDiME and ACE
(on CelebA-HQ the public \texttt{ddpm-ema-celebahq-256} checkpoint), the I2SB inpainter of
RCSB, and the VAE and conditional flow of LeapFactual.
For LeapFactual we report the original latent size (64). A variant with a 512-dimensional
latent, which reconstructs better at $256$\,px, is reported in the appendix.
\ours{} uses a DiffAE trained on each dataset (on CelebA-HQ the official FFHQ-256 model),
100 DDIM steps for inversion and rendering, and the hyper-parameters identical across all datasets and tasks (see Appendix).

A counterfactual should change the decision of the explained classifier, for a reason that
is recognised beyond it, while staying close to the input and being realistic. We report seven
measures grouped by these three requirements (details in the Appendix).
\textbf{Explained classifier.} The flip rate (FR) is the fraction of counterfactuals that
the explained classifier assigns to the target class, and COUT~\cite{khorram2022cycle}
measures how consistently the transition from $x$ to $x'$ moves this classifier towards
the target class. An adversarial attack already reaches a perfect flip rate.
\textbf{Beyond the explained classifier.} These measures implement the tests of
Sec.~\ref{sec:cfaa}. We use two independent oracles that never take part in generation,
on CelebA-HQ the attribute oracle released with DiME~\cite{jeanneret2022dime} and a
DenseNet-121, elsewhere two DenseNet-121 trained with different seeds. Oracle validity
(Oracle) is the fraction of counterfactuals assigned to the target class by at least one of
them, so that a genuine change missed by a single oracle is not discarded. AUC$_\mathrm{rob}$ is the validity averaged over increasing
strengths of JPEG compression, blur, noise, and rescaling, and
AUC$_\mathrm{DP}$ the same for diffusion purification alone~\cite{nie2022diffpure}. A
semantic change typically survives such transformations, whereas a small adversarial
perturbation usually does not.
\textbf{Proximity and realism.} LPIPS~\cite{zhang2018lpips} measures the distance between
the counterfactual and the input, and CMMD~\cite{jayasumana2024cmmd} the distance between
the CLIP embeddings of counterfactuals and source images, which, unlike FID, is reliable
with a few hundred samples.

As argued in Sec.~\ref{sec:cfaa}, FR, Oracle and the AUCs are computed on all
counterfactuals, whereas COUT, LPIPS and CMMD are computed only on counterfactuals that
flip the explained classifier and are confirmed by at least one oracle. Results in the
standard setting, without this filter, are reported in the Appendix.

\paragraph{Results.}
\label{sec:results}
Fig.~\ref{fig:qualitative} shows typical counterfactuals. The baselines either leave the
image almost unchanged, add artefacts or replace it with a new rendering, while \ours{}
makes a localised, visible change of the requested attribute (more examples in the
Appendix). Table~\ref{tab:main} confirms this picture, with \ours{} best or second best in
16 of the 21 dataset-metric pairs.

The measures of the explained classifier alone do not separate explanations from attacks,
since the PGD attack also flips the classifier on every image. On these measures \ours{} is
close to the best method, RCSB.

The methods differ most beyond the explained classifier. Several baselines flip the
classifier without a recognisable change. RCSB, for instance, flips it on almost every AFHQ
image, but the oracle confirms only 7\% of them. \ours{} has the highest oracle validity and
robustness on every dataset and stays much closer to real images of the target class than
to the attack, whereas on CelebA-HQ and AFHQ DiME, MaskDiME and ACE end closer to the attack.

The smallest distances to the input belong to methods that barely change the image, such
as MaskDiME, and these changes are rarely confirmed by the oracle. \ours{} is about as close
to the input as RCSB and ACE, except on AFHQ, where changing the species requires a larger
edit, and it is the most realistic method on CelebA-HQ.

\begin{figure}[t]
  \centering
  \includegraphics[width=\columnwidth]{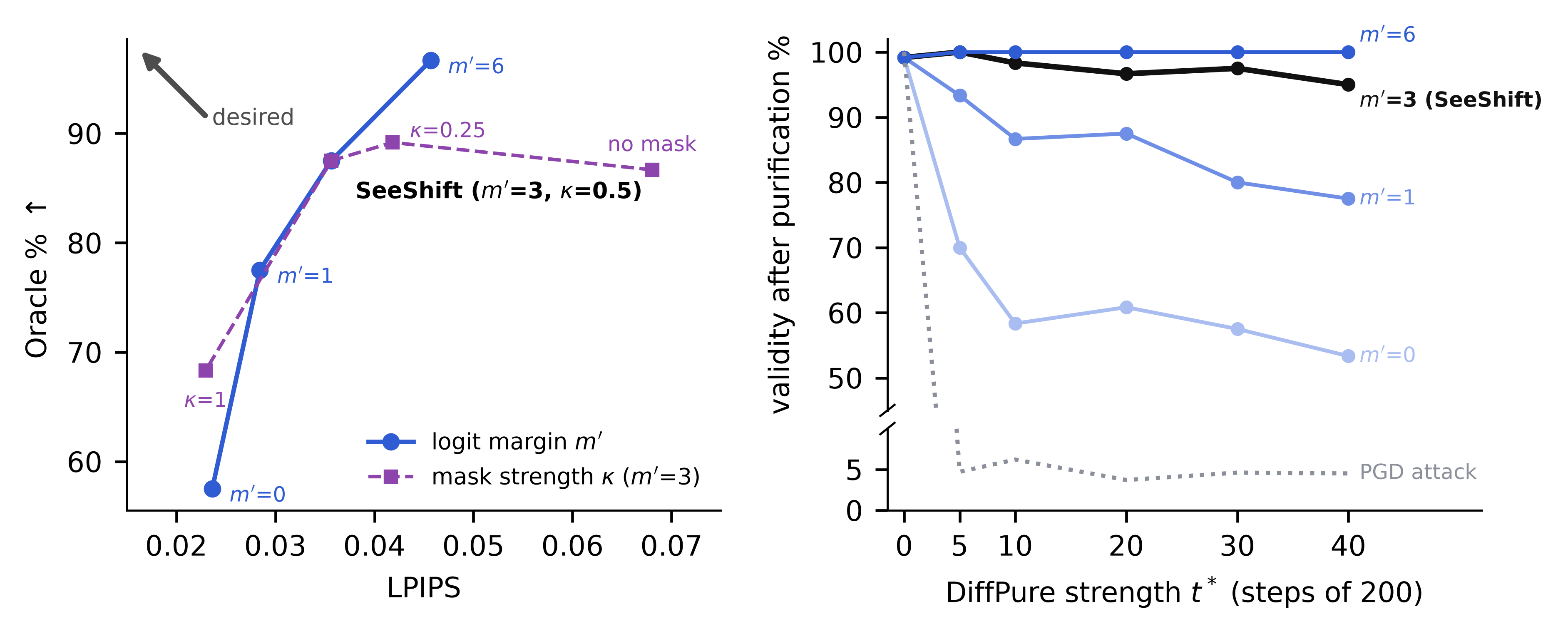}
\caption{\textbf{Ablation of the margin $m$ and the mask strength $\kappa$} (CelebA-HQ
\emph{Smiling}). \textbf{Left:} oracle validity vs.\ LPIPS. \textbf{Right:} validity under
purification of increasing strength $t^*$ (PGD for reference). A larger margin buys robustness
at a small cost in LPIPS, and the mask lowers LPIPS at no cost in validity.}
  \label{fig:ablations}
\end{figure}

\paragraph{Ablation.}
Fig.~\ref{fig:ablations} studies the two parameters that shape the edit of \ours{} on
CelebA-HQ \emph{Smiling}. The logit margin $m$ trades proximity for validity. Without a
margin \ours{} is about as close to the input as MaskDiME, but only about half of its
counterfactuals survive strong purification, the same fragile, near-boundary behaviour as
the baselines. Increasing $m$ makes the counterfactuals more often confirmed by the oracle
and more robust to purification, at the cost of a modest increase in LPIPS, and the default
$m=3$ keeps almost all of them valid even under the strongest purification. The residual
mask removes changes that the edit does not need. Without it LPIPS almost doubles with no
gain in oracle validity, whereas a too strong mask ($\kappa=1$) also suppresses the change
itself and lowers validity. The default $\kappa=0.5$ balances the two.

\paragraph{Physician evaluation on chest X-rays.}
\label{sec:expert}
Medicine is a sensitive domain, in which the automatic evaluation should be complemented
by experts who judge whether the change is \emph{clinically meaningful}. We therefore asked two physicians, a
radiologist and a cardiology resident, to assess the counterfactuals on NIH ChestX-ray14 in
a blinded study.

We use three findings with a well-defined radiological appearance (\emph{Cardiomegaly},
\emph{Effusion}, \emph{Edema}) in both directions, on cases from the automatic evaluation
selected without looking at any method's output. For each case the physician sees the
original next to the anonymised counterfactuals of all methods in random order, rates
whether the requested finding was added or removed, whether the change is in the
anatomically correct place and whether the image still shows the same patient, and finally
selects the best version (full protocol in the Appendix).

\begin{table}[t]
\centering
\small
\setlength{\tabcolsep}{4pt}
\caption{\textbf{Physician evaluation on chest X-rays.} Mean scores (1--5, 95\% bootstrap CIs) for the requested change and the fidelity to the patient, and shares of clear changes (score $\geq4$) and of best versions. \ours{} achieves the change far more often, while MaskDiME stays faithful only by barely changing the image.}
\label{tab:expert}
\resizebox{\columnwidth}{!}{%
\begin{tabular}{lcccc}
\toprule
Method & Change $\uparrow$ & Fidelity $\uparrow$ & Change $\geq 4$ $\uparrow$ & Best $\uparrow$ \\
\midrule
DiME & 1.71\,{\scriptsize[1.46, 1.96]} & 2.82\,{\scriptsize[2.62, 3.04]} & 6\%& 4\% \\
MaskDiME & 1.08\,{\scriptsize[1.00, 1.24]} & \textbf{5.00}\,{\scriptsize[5.00, 5.00]} & 2\%  & 0\% \\
ACE & 1.90\,{\scriptsize[1.62, 2.19]} & 3.65\,{\scriptsize[3.40, 3.90]} & 8\%  & 0\% \\
RCSB & \underline{2.50}\,{\scriptsize[2.15, 2.85]} & 3.48\,{\scriptsize[3.22, 3.73]} & \underline{17\%}   & \underline{10\%} \\
LeapFactual & 2.17\,{\scriptsize[1.88, 2.48]} & 1.88\,{\scriptsize[1.63, 2.14]} & 13\%  & 2\% \\
\textbf{\ours{}} & \textbf{3.92}\,{\scriptsize[3.49, 4.31]} & \underline{3.96}\,{\scriptsize[3.74, 4.20]} & \textbf{73\%} & \textbf{83\%} \\
\bottomrule
\end{tabular}
}
\end{table}

\begin{figure}[t]
  \centering
  \includegraphics[width=0.8\columnwidth]{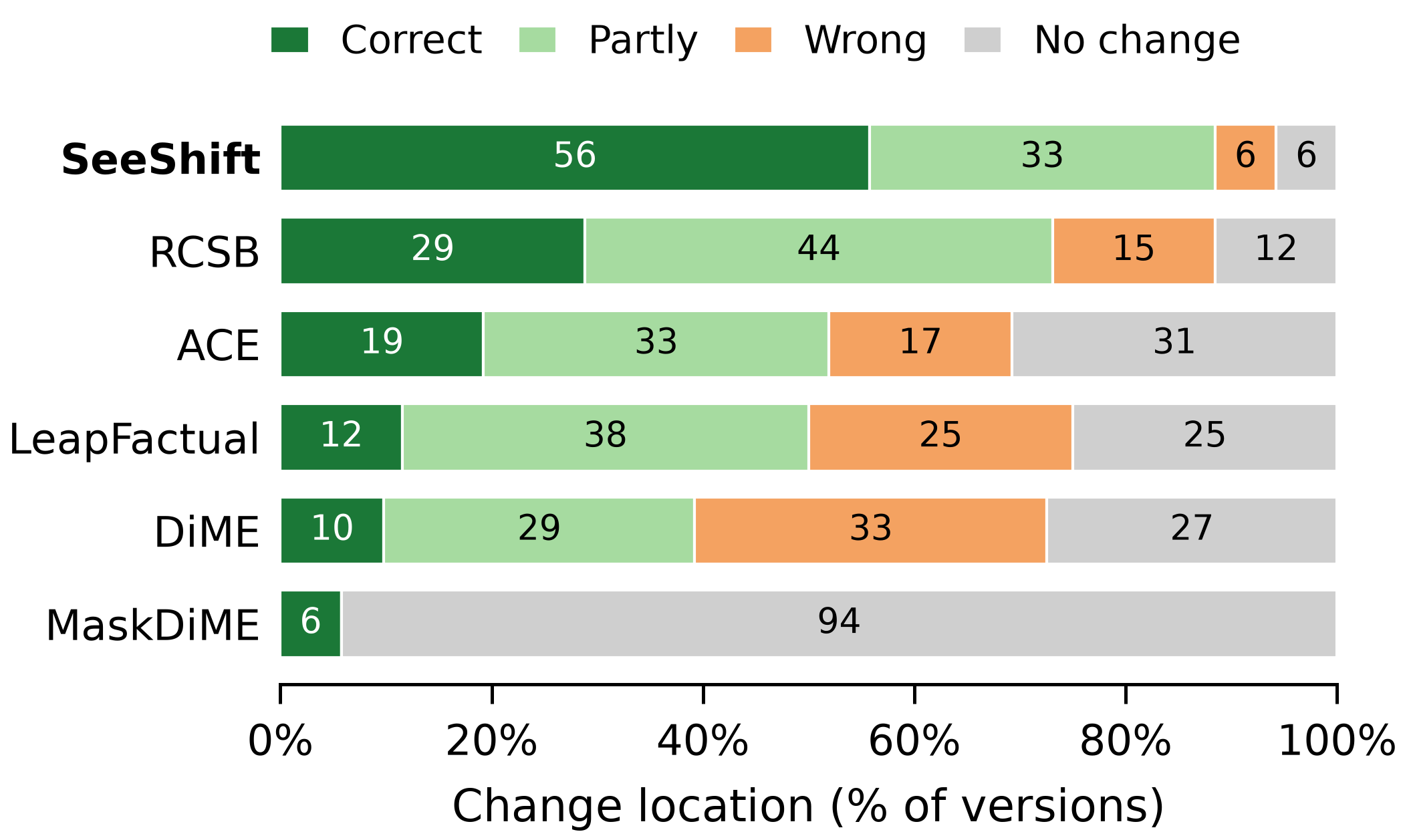}
  \caption{\textbf{Is the change in the right place?} Physicians' rating of the location of
  every rated change (Cardiomegaly, Effusion and Edema, both directions). \ours{} places it
  correctly about twice as often as the best baseline, while the baselines more often make no
  change or change the wrong region.}
  \label{fig:expert_location}
\end{figure}

Table~\ref{tab:expert} summarises the ratings. Physicians saw a clear change of the
requested finding far more often for \ours{} than for any baseline (73\% of cases vs.\ at
most 17\%) and chose it as the best version in 83\% of cases. Its change is also in the
anatomically correct place about twice as often as for the best baseline
(Fig.~\ref{fig:expert_location}). The ratings expose the gap between automatic and clinical
validity (compare with \Cref{tab:main}). RCSB flips the explained classifier in nearly every case, yet physicians rarely
see the requested finding, and DiME, ACE and MaskDiME almost never produce a visible one.
MaskDiME keeps the patient intact only because it barely changes the image, in line with
its lowest LPIPS in Table~\ref{tab:main}. Among the methods that do make a change, \ours{}
best preserves the patient.

\section{Related work}
\label{sec:related}

Counterfactual explanations~\cite{wachter2017counterfactual,verma2020survey,guidotti2022survey}
computed directly in pixel space produce adversarial noise unless the classifier is
robust~\cite{augustin2020adversarial,boreiko2022sparse}, so later methods search the latent
space of a generative model, first VAEs and
GANs~\cite{joshi2019revise,rodriguez2021dive,lang2021stylex,khorram2022cycle,jacob2022steex}
and now diffusion
models~\cite{augustin2022dvce,jeanneret2022dime,farid2023ldce,weng2024fastdime,jeanneret2024time}.
DiME~\cite{jeanneret2022dime} guides a DDPM with the classifier gradient,
ACE~\cite{jeanneret2023ace} attacks the classifier through a DDPM filter and inpaints the
result, MaskDiME~\cite{maskdime} restricts the guidance of DiME to a gradient-based mask, and
RCSB~\cite{rcsb} guides a Schr{\"o}dinger bridge inpainter~\cite{liu2023i2sb} inside a given
region. All of them steer the pixels of each image with the classifier gradient. In contrast,
LeapFactual~\cite{leapfactual} learns a flow-matching~\cite{lipman2023flow} transport
in the latent space of an autoencoder. Other works, such as Global Counterfactual
Directions~\cite{sobieski2024gcd} and
DiDAE~\cite{bender2026didae}, edit a code decoded by a diffusion autoencoder, but along
directions shared by all images or in a foundation-model embedding. Counterfactuals are also used for chest
radiographs~\cite{cohen2021gifsplanation,singla2023explaining}.

The relation between counterfactuals and adversarial examples has been studied mostly
conceptually or on tabular
data~\cite{freiesleben2022intriguing,pawelczyk2022exploring,browne2020semantics}, and
adversarial examples have been linked to predictive but non-robust
features~\cite{ilyas2019adversarial}. Visual
counterfactuals are usually evaluated with the explained classifier, an attribute oracle and
proximity~\cite{jeanneret2022dime,jeanneret2023ace,khorram2022cycle}, although an oracle may
share shortcuts with the explained model~\cite{geirhos2020shortcut}. We add simple tests that
small adversarial perturbations typically fail, borrowing diffusion purification from
adversarial defence~\cite{nie2022diffpure}.

\section{Conclusions}
\label{sec:conclusions}

This work studies when visual counterfactual explanations behave like adversarial examples and introduces an evaluation protocol that checks whether the change is confirmed by an independent oracle and survives image transformations such as diffusion purification. Under this protocol, many counterfactuals of current state-of-the-art methods behave more like adversarial examples. To address this problem, we proposed \ours{}, which performs semantic edits in the latent
space of a diffusion autoencoder instead of optimising pixels with the classifier gradient.
Its counterfactuals were confirmed by the oracle and survived the transformations most
often on all three datasets, and physicians recognised its changes on chest radiographs far
more often than those of competing methods. Our findings provide practitioners with complementary diagnostics of behaviour consistent with adversarial edits and a method whose counterfactuals are more often recognised independently.

\paragraph{Limitations.} Independent oracles can share classifier shortcuts, and image transformations may preserve adversarial edits or remove genuine class evidence. These diagnostics therefore support semantic consistency but do not establish which features caused the classifier’s decision to change. \ours{} is limited by the representation and quality of its autoencoder. Our medical study uses $256\times256$ images and two physicians, so larger studies at diagnostic resolution are needed before clinical use.

\section{LLM Usage Statement}

We used generative AI tools to write and run code for the experiments, the baselines, the
evaluation, and the tables and figures, to check that the numbers reported in the text match
the experimental results, and to draft and edit parts of the text. The research questions,
the method, the experimental design and all decisions originated with the authors, who
reviewed every AI-assisted output and take full responsibility for the content.

{
    \small
    \bibliographystyle{ieeenat_fullname}
    \bibliography{main}

\begin{thebibliography}{42}
\providecommand{\natexlab}[1]{#1}
\providecommand{\url}[1]{\texttt{#1}}
\expandafter\ifx\csname urlstyle\endcsname\relax
  \providecommand{\doi}[1]{doi: #1}\else
  \providecommand{\doi}{doi: \begingroup \urlstyle{rm}\Url}\fi

\bibitem[Augustin et~al.(2020)Augustin, Meinke, and Hein]{augustin2020adversarial}
Maximilian Augustin, Alexander Meinke, and Matthias Hein.
\newblock Adversarial robustness on in- and out-distribution improves explainability.
\newblock In \emph{European Conference on Computer Vision (ECCV)}, 2020.

\bibitem[Augustin et~al.(2022)Augustin, Boreiko, Croce, and Hein]{augustin2022dvce}
Maximilian Augustin, Valentyn Boreiko, Francesco Croce, and Matthias Hein.
\newblock Diffusion visual counterfactual explanations.
\newblock In \emph{Advances in Neural Information Processing Systems (NeurIPS)}, 2022.

\bibitem[Bender and Morik(2026)]{bender2026didae}
Sidney Bender and Marco Morik.
\newblock Visual disentangled diffusion autoencoders: Scalable counterfactual generation for foundation models.
\newblock In \emph{International Conference on Learning Representations (ICLR)}, 2026.

\bibitem[Boreiko et~al.(2022)Boreiko, Augustin, Croce, Berens, and Hein]{boreiko2022sparse}
Valentyn Boreiko, Maximilian Augustin, Francesco Croce, Philipp Berens, and Matthias Hein.
\newblock Sparse visual counterfactual explanations in image space.
\newblock In \emph{DAGM German Conference on Pattern Recognition (GCPR)}, 2022.

\bibitem[Browne and Swift(2020)]{browne2020semantics}
Kieran Browne and Ben Swift.
\newblock Semantics and explanation: Why counterfactual explanations produce adversarial examples in deep neural networks.
\newblock \emph{arXiv preprint arXiv:2012.10076}, 2020.

\bibitem[Cao et~al.(2025)Cao, Zhao, Krieger, Scharr, and Assent]{leapfactual}
Zhuo Cao, Xuan Zhao, Lena Krieger, Hanno Scharr, and Ira Assent.
\newblock {LeapFactual}: Reliable visual counterfactual explanation using conditional flow matching.
\newblock In \emph{Advances in Neural Information Processing Systems (NeurIPS)}, 2025.
\newblock arXiv:2510.14623.

\bibitem[Choi et~al.(2020)Choi, Uh, Yoo, and Ha]{choi2020stargan}
Yunjey Choi, Youngjung Uh, Jaejun Yoo, and Jung-Woo Ha.
\newblock {StarGAN v2}: Diverse image synthesis for multiple domains.
\newblock In \emph{Proceedings of the IEEE/CVF Conference on Computer Vision and Pattern Recognition (CVPR)}, 2020.

\bibitem[Cohen et~al.(2021)Cohen, Brooks, En, Zucker, Pareek, Lungren, and Chaudhari]{cohen2021gifsplanation}
Joseph~Paul Cohen, Rupert Brooks, Sovann En, Evan Zucker, Anuj Pareek, Matthew~P. Lungren, and Akshay Chaudhari.
\newblock Gifsplanation via latent shift: A simple autoencoder approach to counterfactual generation for chest {X}-rays.
\newblock In \emph{Medical Imaging with Deep Learning (MIDL)}, 2021.

\bibitem[Couairon et~al.(2023)Couairon, Verbeek, Schwenk, and Cord]{couairon2023diffedit}
Guillaume Couairon, Jakob Verbeek, Holger Schwenk, and Matthieu Cord.
\newblock {DiffEdit}: Diffusion-based semantic image editing with mask guidance.
\newblock In \emph{International Conference on Learning Representations (ICLR)}, 2023.

\bibitem[Dhariwal and Nichol(2021)]{dhariwal2021diffusion}
Prafulla Dhariwal and Alexander Nichol.
\newblock Diffusion models beat {GANs} on image synthesis.
\newblock In \emph{Advances in Neural Information Processing Systems (NeurIPS)}, 2021.

\bibitem[Farid et~al.(2023)Farid, Schrodi, Argus, and Brox]{farid2023ldce}
Karim Farid, Simon Schrodi, Max Argus, and Thomas Brox.
\newblock Latent diffusion counterfactual explanations.
\newblock \emph{arXiv preprint arXiv:2310.06668}, 2023.

\bibitem[Freiesleben(2022)]{freiesleben2022intriguing}
Timo Freiesleben.
\newblock The intriguing relation between counterfactual explanations and adversarial examples.
\newblock \emph{Minds and Machines}, 32:\penalty0 77--109, 2022.

\bibitem[Geirhos et~al.(2020)Geirhos, Jacobsen, Michaelis, Zemel, Brendel, Bethge, and Wichmann]{geirhos2020shortcut}
Robert Geirhos, J{\"o}rn-Henrik Jacobsen, Claudio Michaelis, Richard Zemel, Wieland Brendel, Matthias Bethge, and Felix~A. Wichmann.
\newblock Shortcut learning in deep neural networks.
\newblock \emph{Nature Machine Intelligence}, 2\penalty0 (11):\penalty0 665--673, 2020.

\bibitem[Goodfellow et~al.(2015)Goodfellow, Shlens, and Szegedy]{goodfellow2015explaining}
Ian~J. Goodfellow, Jonathon Shlens, and Christian Szegedy.
\newblock Explaining and harnessing adversarial examples.
\newblock In \emph{International Conference on Learning Representations (ICLR)}, 2015.

\bibitem[Guidotti(2024)]{guidotti2022survey}
Riccardo Guidotti.
\newblock Counterfactual explanations and how to find them: Literature review and benchmarking.
\newblock \emph{Data Mining and Knowledge Discovery}, 2024.

\bibitem[Guo et~al.(2026)Guo, Christensen, Dahl, and Hannemose]{maskdime}
Changlu Guo, Anders~Nymark Christensen, Anders~Bjorholm Dahl, and Morten~Rieger Hannemose.
\newblock {MaskDiME}: Adaptive masked diffusion for precise and efficient visual counterfactual explanations.
\newblock In \emph{Proceedings of the IEEE/CVF Conference on Computer Vision and Pattern Recognition (CVPR)}, 2026.
\newblock arXiv:2602.18792.

\bibitem[Ilyas et~al.(2019)Ilyas, Santurkar, Tsipras, Engstrom, Tran, and Madry]{ilyas2019adversarial}
Andrew Ilyas, Shibani Santurkar, Dimitris Tsipras, Logan Engstrom, Brandon Tran, and Aleksander Madry.
\newblock Adversarial examples are not bugs, they are features.
\newblock In \emph{Advances in Neural Information Processing Systems (NeurIPS)}, 2019.

\bibitem[Jacob et~al.(2022)Jacob, Zablocki, Ben-Younes, Chen, P{\'e}rez, and Cord]{jacob2022steex}
Paul Jacob, {\'E}loi Zablocki, H{\'e}di Ben-Younes, Micka{\"e}l Chen, Patrick P{\'e}rez, and Matthieu Cord.
\newblock {STEEX}: Steering counterfactual explanations with semantics.
\newblock In \emph{European Conference on Computer Vision (ECCV)}, 2022.

\bibitem[Jayasumana et~al.(2024)Jayasumana, Ramalingam, Veit, Glasner, Chakrabarti, and Kumar]{jayasumana2024cmmd}
Sadeep Jayasumana, Srikumar Ramalingam, Andreas Veit, Daniel Glasner, Ayan Chakrabarti, and Sanjiv Kumar.
\newblock Rethinking {FID}: Towards a better evaluation metric for image generation.
\newblock In \emph{Proceedings of the IEEE/CVF Conference on Computer Vision and Pattern Recognition (CVPR)}, 2024.

\bibitem[Jeanneret et~al.(2022)Jeanneret, Simon, and Jurie]{jeanneret2022dime}
Guillaume Jeanneret, Lo{\"i}c Simon, and Fr{\'e}d{\'e}ric Jurie.
\newblock Diffusion models for counterfactual explanations.
\newblock In \emph{Proceedings of the Asian Conference on Computer Vision (ACCV)}, 2022.

\bibitem[Jeanneret et~al.(2023)Jeanneret, Simon, and Jurie]{jeanneret2023ace}
Guillaume Jeanneret, Lo{\"i}c Simon, and Fr{\'e}d{\'e}ric Jurie.
\newblock Adversarial counterfactual visual explanations.
\newblock In \emph{Proceedings of the IEEE/CVF Conference on Computer Vision and Pattern Recognition (CVPR)}, 2023.

\bibitem[Jeanneret et~al.(2024)Jeanneret, Simon, and Jurie]{jeanneret2024time}
Guillaume Jeanneret, Lo{\"i}c Simon, and Fr{\'e}d{\'e}ric Jurie.
\newblock Text-to-image models for counterfactual explanations: A black-box approach.
\newblock In \emph{IEEE/CVF Winter Conference on Applications of Computer Vision (WACV)}, 2024.

\bibitem[Joshi et~al.(2019)Joshi, Koyejo, Vijitbenjaronk, Kim, and Ghosh]{joshi2019revise}
Shalmali Joshi, Oluwasanmi Koyejo, Warut Vijitbenjaronk, Been Kim, and Joydeep Ghosh.
\newblock Towards realistic individual recourse and actionable explanations in black-box decision making systems.
\newblock \emph{arXiv preprint arXiv:1907.09615}, 2019.

\bibitem[Karras et~al.(2018)Karras, Aila, Laine, and Lehtinen]{karras2018progressive}
Tero Karras, Timo Aila, Samuli Laine, and Jaakko Lehtinen.
\newblock Progressive growing of {GANs} for improved quality, stability, and variation.
\newblock In \emph{International Conference on Learning Representations (ICLR)}, 2018.

\bibitem[Khorram and Fuxin(2022)]{khorram2022cycle}
Saeed Khorram and Li Fuxin.
\newblock Cycle-consistent counterfactuals by latent transformations.
\newblock In \emph{Proceedings of the IEEE/CVF Conference on Computer Vision and Pattern Recognition (CVPR)}, 2022.

\bibitem[Lang et~al.(2021)Lang, Gandelsman, Yarom, Wald, Elidan, Hassidim, Freeman, Isola, Globerson, Irani, and Mosseri]{lang2021stylex}
Oran Lang, Yossi Gandelsman, Michal Yarom, Yoav Wald, Gal Elidan, Avinatan Hassidim, William~T. Freeman, Phillip Isola, Amir Globerson, Michal Irani, and Inbar Mosseri.
\newblock Explaining in style: Training a {GAN} to explain a classifier in {StyleSpace}.
\newblock In \emph{Proceedings of the IEEE/CVF International Conference on Computer Vision (ICCV)}, 2021.

\bibitem[Lipman et~al.(2023)Lipman, Chen, Ben-Hamu, Nickel, and Le]{lipman2023flow}
Yaron Lipman, Ricky T.~Q. Chen, Heli Ben-Hamu, Maximilian Nickel, and Matt Le.
\newblock Flow matching for generative modeling.
\newblock In \emph{International Conference on Learning Representations (ICLR)}, 2023.

\bibitem[Liu et~al.(2023)Liu, Vahdat, Huang, Theodorou, Nie, and Anandkumar]{liu2023i2sb}
Guan-Horng Liu, Arash Vahdat, De-An Huang, Evangelos~A. Theodorou, Weili Nie, and Anima Anandkumar.
\newblock {I$^2$SB}: Image-to-image {Schr{\"o}dinger} bridge.
\newblock In \emph{International Conference on Machine Learning (ICML)}, 2023.

\bibitem[Madry et~al.(2018)Madry, Makelov, Schmidt, Tsipras, and Vladu]{madry2018towards}
Aleksander Madry, Aleksandar Makelov, Ludwig Schmidt, Dimitris Tsipras, and Adrian Vladu.
\newblock Towards deep learning models resistant to adversarial attacks.
\newblock In \emph{International Conference on Learning Representations (ICLR)}, 2018.

\bibitem[Nie et~al.(2022)Nie, Guo, Huang, Xiao, Vahdat, and Anandkumar]{nie2022diffpure}
Weili Nie, Brandon Guo, Yujia Huang, Chaowei Xiao, Arash Vahdat, and Anima Anandkumar.
\newblock Diffusion models for adversarial purification.
\newblock In \emph{International Conference on Machine Learning (ICML)}, 2022.

\bibitem[Pawelczyk et~al.(2022)Pawelczyk, Agarwal, Joshi, Upadhyay, and Lakkaraju]{pawelczyk2022exploring}
Martin Pawelczyk, Chirag Agarwal, Shalmali Joshi, Sohini Upadhyay, and Himabindu Lakkaraju.
\newblock Exploring counterfactual explanations through the lens of adversarial examples: A theoretical and empirical analysis.
\newblock In \emph{International Conference on Artificial Intelligence and Statistics (AISTATS)}, 2022.

\bibitem[Preechakul et~al.(2022)Preechakul, Chatthee, Wizadwongsa, and Suwajanakorn]{preechakul2022diffae}
Konpat Preechakul, Nattanat Chatthee, Suttisak Wizadwongsa, and Supasorn Suwajanakorn.
\newblock Diffusion autoencoders: Toward a meaningful and decodable representation.
\newblock In \emph{Proceedings of the IEEE/CVF Conference on Computer Vision and Pattern Recognition (CVPR)}, 2022.

\bibitem[Rodr{\'i}guez et~al.(2021)Rodr{\'i}guez, Caccia, Lacoste, Zamparo, Laradji, Charlin, and Vazquez]{rodriguez2021dive}
Pau Rodr{\'i}guez, Massimo Caccia, Alexandre Lacoste, Lee Zamparo, Issam Laradji, Laurent Charlin, and David Vazquez.
\newblock Beyond trivial counterfactual explanations with diverse valuable explanations.
\newblock In \emph{Proceedings of the IEEE/CVF International Conference on Computer Vision (ICCV)}, 2021.

\bibitem[Singla et~al.(2023)Singla, Eslami, Pollack, Wallace, and Batmanghelich]{singla2023explaining}
Sumedha Singla, Motahhare Eslami, Brian Pollack, Stephen Wallace, and Kayhan Batmanghelich.
\newblock Explaining the black-box smoothly: A counterfactual approach.
\newblock \emph{Medical Image Analysis}, 84:\penalty0 102721, 2023.

\bibitem[Sobieski and Biecek(2024)]{sobieski2024gcd}
Bart{\l}omiej Sobieski and Przemys{\l}aw Biecek.
\newblock Global counterfactual directions.
\newblock In \emph{European Conference on Computer Vision (ECCV)}, 2024.

\bibitem[Sobieski et~al.(2025)Sobieski, Grzywaczewski, Sadlej, Tivnan, and Biecek]{rcsb}
Bart{\l}omiej Sobieski, Jakub Grzywaczewski, Bart{\l}omiej Sadlej, Matthew Tivnan, and Przemys{\l}aw Biecek.
\newblock Rethinking visual counterfactual explanations through region constraint.
\newblock In \emph{International Conference on Learning Representations (ICLR)}, 2025.

\bibitem[Szegedy et~al.(2014)Szegedy, Zaremba, Sutskever, Bruna, Erhan, Goodfellow, and Fergus]{szegedy2014intriguing}
Christian Szegedy, Wojciech Zaremba, Ilya Sutskever, Joan Bruna, Dumitru Erhan, Ian Goodfellow, and Rob Fergus.
\newblock Intriguing properties of neural networks.
\newblock In \emph{International Conference on Learning Representations (ICLR)}, 2014.

\bibitem[Verma et~al.(2024)Verma, Boonsanong, Hoang, Hines, Dickerson, and Shah]{verma2020survey}
Sahil Verma, Varich Boonsanong, Minh Hoang, Keegan Hines, John Dickerson, and Chirag Shah.
\newblock Counterfactual explanations and algorithmic recourses for machine learning: A review.
\newblock \emph{ACM Computing Surveys}, 2024.
\newblock arXiv:2010.10596.

\bibitem[Wachter et~al.(2018)Wachter, Mittelstadt, and Russell]{wachter2017counterfactual}
Sandra Wachter, Brent Mittelstadt, and Chris Russell.
\newblock Counterfactual explanations without opening the black box: Automated decisions and the {GDPR}.
\newblock \emph{Harvard Journal of Law \& Technology}, 31\penalty0 (2):\penalty0 841--887, 2018.

\bibitem[Wang et~al.(2017)Wang, Peng, Lu, Lu, Bagheri, and Summers]{wang2017chestx}
Xiaosong Wang, Yifan Peng, Le Lu, Zhiyong Lu, Mohammadhadi Bagheri, and Ronald~M. Summers.
\newblock {ChestX-ray8}: Hospital-scale chest {X}-ray database and benchmarks on weakly-supervised classification and localization of common thorax diseases.
\newblock In \emph{Proceedings of the IEEE Conference on Computer Vision and Pattern Recognition (CVPR)}, 2017.

\bibitem[Weng et~al.(2024)Weng, Pegios, Petersen, Feragen, and Bigdeli]{weng2024fastdime}
Nina Weng, Paraskevas Pegios, Eike Petersen, Aasa Feragen, and Siavash Bigdeli.
\newblock Fast diffusion-based counterfactuals for shortcut removal and generation.
\newblock In \emph{European Conference on Computer Vision (ECCV)}, 2024.

\bibitem[Zhang et~al.(2018)Zhang, Isola, Efros, Shechtman, and Wang]{zhang2018lpips}
Richard Zhang, Phillip Isola, Alexei~A. Efros, Eli Shechtman, and Oliver Wang.
\newblock The unreasonable effectiveness of deep features as a perceptual metric.
\newblock In \emph{Proceedings of the IEEE Conference on Computer Vision and Pattern Recognition (CVPR)}, 2018.

\end{thebibliography}
}

\clearpage
\appendix
\renewcommand{\thesection}{\Alph{section}}
\renewcommand{\topfraction}{0.9}
\renewcommand{\bottomfraction}{0.6}
\renewcommand{\textfraction}{0.07}
\renewcommand{\floatpagefraction}{0.75}
\renewcommand{\dbltopfraction}{0.9}
\renewcommand{\dblfloatpagefraction}{0.75}
\setcounter{topnumber}{3}
\setcounter{dbltopnumber}{3}
\setcounter{totalnumber}{5}

\FloatBarrier
\section{Are visual counterfactuals adversarial examples? Extended analysis}
\label{app:cfaa}

\begin{figure}[t]
  \centering
  \includegraphics[width=\columnwidth]{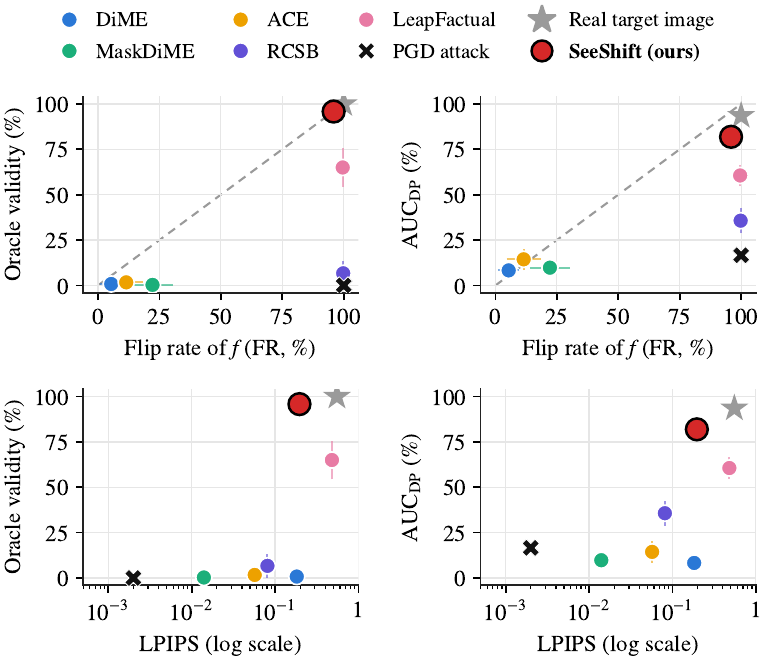}\\[4pt]
  \includegraphics[width=\columnwidth]{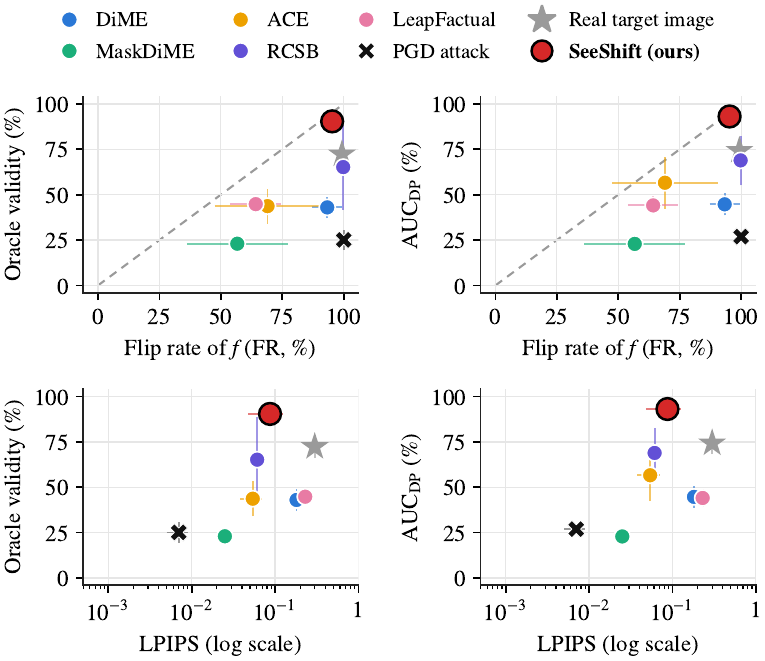}
  \caption{\textbf{Fig.~\ref{fig:cfaa_proximity} on AFHQ (top) and NIH ChestX-ray14 (bottom).}
  Oracle validity and AUC$_\mathrm{DP}$ against the flip rate of the explained classifier and
  against LPIPS to the input. Mean $\pm$ std over tasks; star: nearest real target image,
  cross: PGD attack. Real images are a reference, not an upper bound: on NIH ChestX-ray14 most of
  them lie close to the decision boundary, so \ours{}, rendered at margin $m=3$, can be more
  robust (see text).}
  \label{fig:app_scatter}
\end{figure}

\begin{figure*}[t]
  \centering
  \includegraphics[width=\textwidth]{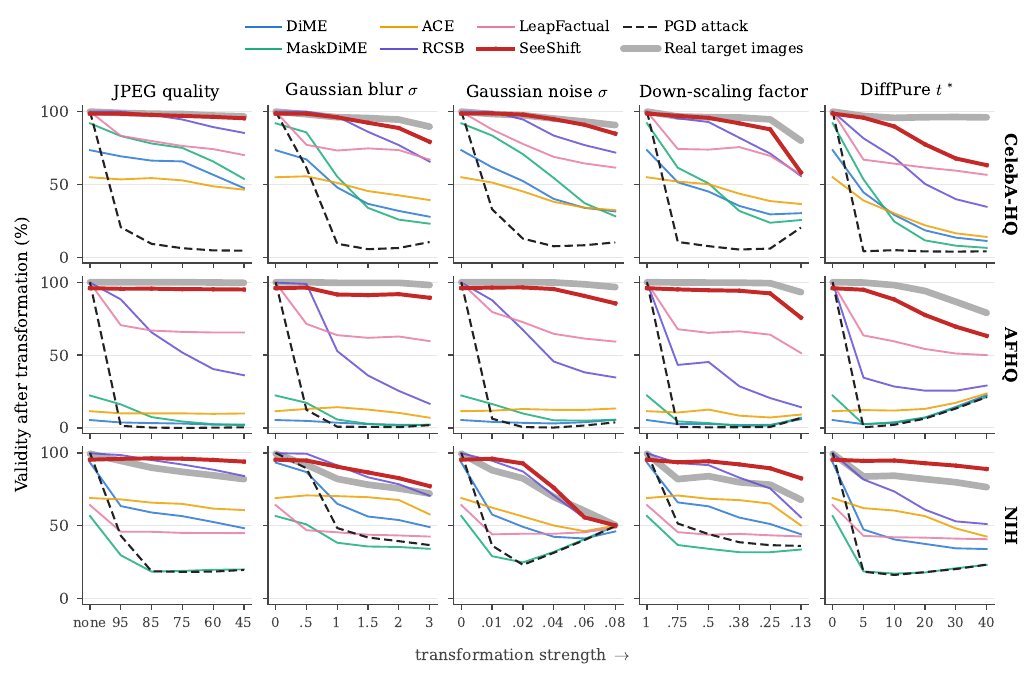}
  \caption{\textbf{Validity under semantics-preserving transformations.} Fraction of
  counterfactuals classified as the target class after each transformation of increasing
  strength (leftmost point: unperturbed image); mean over tasks and directions. Dashed: PGD
  attack; thick grey: all 500 real test images of the target class. The late rise under strong noise on NIH
  ChestX-ray14 is caused by the noise itself, which pushes the classifier towards the positive
  class.}
  \label{fig:app_curves}
\end{figure*}

Section~\ref{sec:cfaa} analyses only CelebA-HQ and, among the transformations, only
diffusion purification. Here we repeat the analysis on AFHQ and NIH ChestX-ray14
(Fig.~\ref{fig:app_scatter}) and for all five transformation families
(Fig.~\ref{fig:app_curves}, Table~\ref{tab:app_transforms}). All numbers are computed over all
counterfactuals, the measures and references are defined in Appendix~\ref{app:metrics}.

\paragraph{AFHQ.}
Changing the species of an animal requires a large, global edit. The gradient-guided
methods mostly fail to make it: DiME, MaskDiME and ACE flip the explained classifier on only
5--22\% of the images, and the oracle confirms almost none of them (at most 1.7\%). RCSB flips
the classifier on almost every image, but within its inpainting region it cannot change the
species, and the oracle confirms only 7\% of its counterfactuals. LeapFactual, which re-renders the whole image, is the most valid
baseline and \ours{} lies next to the real target images in all four panels.

\paragraph{NIH ChestX-ray14.}
Here the two references are closer together. The oracle confirms only 72\% of the real
target images and 25\% of the attacks, so it is a weaker test than on natural images, and
diffusion purification (AUC$_\mathrm{DP}$ 74.3 for real images, 26.9 for PGD) separates them
better. RCSB is the strongest baseline. \ours{} is the only method whose validity under
purification is at the level of real images or above.

\paragraph{Why real images can score below \ours{}.}
The reference for a source image $x$ is the LPIPS-nearest test image that the explained
classifier assigns to the target class (Appendix~\ref{app:metrics}); the curves in Fig.~\ref{fig:app_curves} use all 500 candidates of the opposite direction. It shows what a genuine target image scores
and is not an upper bound. On NIH ChestX-ray14 it falls below \ours{} for two reasons. First, a
real image only has to cross the decision boundary, and most barely do: the median margin
$s\cdot f(x')$ of the nearest real image is 1.3 (88\% below 3), whereas every valid SeeShift counterfactual is rendered with a margin of at least $m=3$. Mild transformations therefore flip real images back first, and the
nearest ones, which lie closest to the source class, are the least robust. The same holds for the weakest CelebA-HQ directions, \eg{}
adding blond hair (median margin 2.3). Second, the oracle often disagrees with $f$ on real
images: when a finding is added, only 36--59\% of the real images that $f$ calls positive are
positive for the oracle. The larger margin is not free: it trades validity for distance
(Fig.~\ref{fig:ablations}), and \ours{} still moves less than half as far from the input as the
real images (LPIPS 0.06--0.20 vs.\ 0.30--0.55).

\paragraph{Other transformations.} JPEG compression, blur, additive noise and
down-scaling confirm the picture of diffusion purification (Fig.~\ref{fig:app_curves}). The PGD
attack loses most of its validity already at the mildest strength of every
family, and real target images keep it. On CelebA-HQ the baselines lie in
between; on AFHQ, DiME, MaskDiME and ACE fall even below the attack, because
they rarely flip the classifier in the first place (Table~\ref{tab:main}), and on NIH
ChestX-ray14 so do MaskDiME. On CelebA-HQ, diffusion
purification is the most demanding family for every counterfactual method and
for the attack. This does not hold uniformly on the other datasets: on NIH
ChestX-ray14 additive noise is harder for real images and for SeeShift, and on
AFHQ the methods that rarely flip the classifier stay near the floor under
every family. On NIH, strong additive noise ($\sigma\geq0.06$) pushes the
classifier towards the positive class regardless of the image content.
Validity then rises for \emph{add} and drops for \emph{remove}, and the average
over both directions brings every method, the real images and the attack to a
similar level.

\begin{table*}[t]
\centering
\caption{\textbf{Validity under each transformation family.} Normalised area
under the curve of validity (explained classifier) against transformation
strength, including the unperturbed image (Appendix~\ref{app:metrics}); the curves of the methods and of the PGD attack are shown in
Fig.~\ref{fig:app_curves}. For real images, Fig.~\ref{fig:app_curves} shows
all 500 test images of the target class, whereas the row \emph{Nearest real
target image} uses only the LPIPS-nearest one for each source image, so the
two do not coincide. AUC$_\text{rob}$ is the mean of the five families. Mean$\pm$std over
tasks, in \%. \textbf{Best} and \underline{second-best} per dataset, references
excluded. The nearest real target image (LPIPS-nearest test image that the
explained classifier assigns to the target class) and the PGD attack are
references, not bounds (Appendix~\ref{app:cfaa}).}
\label{tab:app_transforms}
\footnotesize
\setlength{\tabcolsep}{3pt}
\begin{tabular}{lcccccc}
\toprule
\textbf{Method} & \textbf{JPEG} & \textbf{Blur} & \textbf{Noise} & \textbf{Down-scaling} & \textbf{DiffPure (AUC$_\mathrm{DP}$)} & \textbf{Mean (AUC$_\mathrm{rob}$)} \\
\midrule
\multicolumn{7}{c}{\textit{CelebA-HQ}} \\
\midrule
\textit{Nearest real target image (ref.)} & 98.7 $\pm$ 1.1 & 96.1 $\pm$ 2.5 & 97.1 $\pm$ 2.9 & 95.0 $\pm$ 2.2 & 97.3 $\pm$ 1.8 & 96.9 $\pm$ 1.9 \\
\textit{PGD attack (ref.)} & 18.6 $\pm$ 5.8 & 27.6 $\pm$ 6.1 & 23.3 $\pm$ 6.9 & 17.9 $\pm$ 4.3 & 13.8 $\pm$ 2.9 & 20.3 $\pm$ 5.1 \\
\midrule
DiME & 63.7 $\pm$ 5.9 & 46.8 $\pm$ 11.2 & 48.1 $\pm$ 8.1 & 42.6 $\pm$ 12.0 & 29.6 $\pm$ 7.9 & 46.2 $\pm$ 8.8 \\
MaskDiME & 75.0 $\pm$ 24.6 & 51.7 $\pm$ 17.4 & 61.2 $\pm$ 22.2 & 45.3 $\pm$ 17.6 & 29.4 $\pm$ 11.4 & 52.5 $\pm$ 18.2 \\
ACE & 52.0 $\pm$ 24.0 & 48.3 $\pm$ 24.9 & 42.4 $\pm$ 18.0 & 46.0 $\pm$ 23.3 & 28.4 $\pm$ 14.3 & 43.4 $\pm$ 20.8 \\
RCSB & \underline{94.9 $\pm$ 7.5} & \underline{88.5 $\pm$ 11.0} & \underline{88.2 $\pm$ 13.0} & \underline{83.9 $\pm$ 14.3} & 61.5 $\pm$ 25.0 & \underline{83.4 $\pm$ 13.8} \\
LeapFactual & 79.8 $\pm$ 10.1 & 76.5 $\pm$ 7.9 & 75.9 $\pm$ 6.8 & 74.4 $\pm$ 6.9 & \underline{66.1 $\pm$ 7.1} & 74.5 $\pm$ 6.8 \\
\ours{} & \textbf{97.3 $\pm$ 1.9} & \textbf{92.9 $\pm$ 6.4} & \textbf{94.8 $\pm$ 4.5} & \textbf{90.2 $\pm$ 5.8} & \textbf{82.4 $\pm$ 15.5} & \textbf{91.5 $\pm$ 6.5} \\
\midrule
\multicolumn{7}{c}{\textit{AFHQ}} \\
\midrule
\textit{Nearest real target image (ref.)} & 99.8 $\pm$ 0.3 & 99.7 $\pm$ 0.4 & 99.4 $\pm$ 0.2 & 98.9 $\pm$ 0.8 & 93.5 $\pm$ 2.1 & 98.3 $\pm$ 0.5 \\
\textit{PGD attack (ref.)} & 10.4 $\pm$ 0.3 & 13.1 $\pm$ 2.3 & 12.2 $\pm$ 0.5 & 11.1 $\pm$ 0.9 & 16.6 $\pm$ 2.4 & 12.7 $\pm$ 1.0 \\
\midrule
DiME & 3.2 $\pm$ 2.7 & 3.4 $\pm$ 3.3 & 4.0 $\pm$ 2.8 & 3.0 $\pm$ 2.4 & 8.3 $\pm$ 3.7 & 4.4 $\pm$ 2.6 \\
MaskDiME & 8.5 $\pm$ 3.1 & 7.9 $\pm$ 4.4 & 10.1 $\pm$ 3.1 & 5.1 $\pm$ 2.9 & 9.8 $\pm$ 3.1 & 8.3 $\pm$ 3.0 \\
ACE & 10.1 $\pm$ 4.5 & 11.9 $\pm$ 8.8 & 12.4 $\pm$ 6.4 & 9.8 $\pm$ 5.8 & 14.4 $\pm$ 5.9 & 11.7 $\pm$ 6.1 \\
RCSB & 62.8 $\pm$ 9.6 & 54.2 $\pm$ 8.1 & 61.2 $\pm$ 8.4 & 38.9 $\pm$ 7.2 & 35.7 $\pm$ 7.0 & 50.6 $\pm$ 7.5 \\
LeapFactual & \underline{70.3 $\pm$ 12.8} & \underline{67.8 $\pm$ 11.8} & \underline{71.5 $\pm$ 10.4} & \underline{67.8 $\pm$ 11.9} & \underline{60.6 $\pm$ 5.9} & \underline{67.6 $\pm$ 10.1} \\
\ours{} & \textbf{95.4 $\pm$ 1.1} & \textbf{92.7 $\pm$ 1.7} & \textbf{93.9 $\pm$ 1.9} & \textbf{92.4 $\pm$ 2.5} & \textbf{81.9 $\pm$ 4.1} & \textbf{91.3 $\pm$ 2.1} \\
\midrule
\multicolumn{7}{c}{\textit{NIH ChestX-ray14}} \\
\midrule
\textit{Nearest real target image (ref.)} & 84.4 $\pm$ 8.3 & 73.9 $\pm$ 13.5 & 65.7 $\pm$ 11.2 & 71.8 $\pm$ 12.2 & 74.3 $\pm$ 6.1 & 74.0 $\pm$ 9.7 \\
\textit{PGD attack (ref.)} & 31.7 $\pm$ 7.1 & 57.5 $\pm$ 3.4 & 41.2 $\pm$ 2.5 & 47.8 $\pm$ 4.0 & 26.9 $\pm$ 0.6 & 41.0 $\pm$ 1.0 \\
\midrule
DiME & 60.5 $\pm$ 7.1 & 66.7 $\pm$ 5.7 & 52.1 $\pm$ 1.7 & 61.0 $\pm$ 5.0 & 44.7 $\pm$ 6.1 & 57.0 $\pm$ 4.8 \\
MaskDiME & 25.1 $\pm$ 1.9 & 41.2 $\pm$ 7.6 & 36.0 $\pm$ 6.3 & 36.0 $\pm$ 6.1 & 22.9 $\pm$ 2.8 & 32.2 $\pm$ 4.5 \\
ACE & 65.1 $\pm$ 21.0 & 68.4 $\pm$ 18.8 & 54.9 $\pm$ 11.7 & 66.3 $\pm$ 19.0 & 56.6 $\pm$ 14.3 & 62.3 $\pm$ 16.8 \\
RCSB & \underline{93.2 $\pm$ 7.6} & \underline{87.5 $\pm$ 13.8} & \underline{76.6 $\pm$ 7.9} & \underline{84.2 $\pm$ 14.2} & \underline{68.9 $\pm$ 13.7} & \underline{82.1 $\pm$ 11.4} \\
LeapFactual & 47.3 $\pm$ 3.9 & 46.6 $\pm$ 4.5 & 47.0 $\pm$ 6.8 & 46.1 $\pm$ 3.4 & 44.1 $\pm$ 5.0 & 46.2 $\pm$ 4.5 \\
\ours{} & \textbf{95.6 $\pm$ 3.5} & \textbf{88.2 $\pm$ 10.7} & \textbf{78.7 $\pm$ 1.6} & \textbf{91.7 $\pm$ 5.8} & \textbf{93.1 $\pm$ 4.1} & \textbf{89.4 $\pm$ 4.8} \\
\bottomrule
\end{tabular}
\end{table*}

\FloatBarrier
\section{Results: qualitative examples}
\label{app:qualitative}

\begin{figure*}[p]
  \centering
  \includegraphics[width=\textwidth,height=0.88\textheight,keepaspectratio]{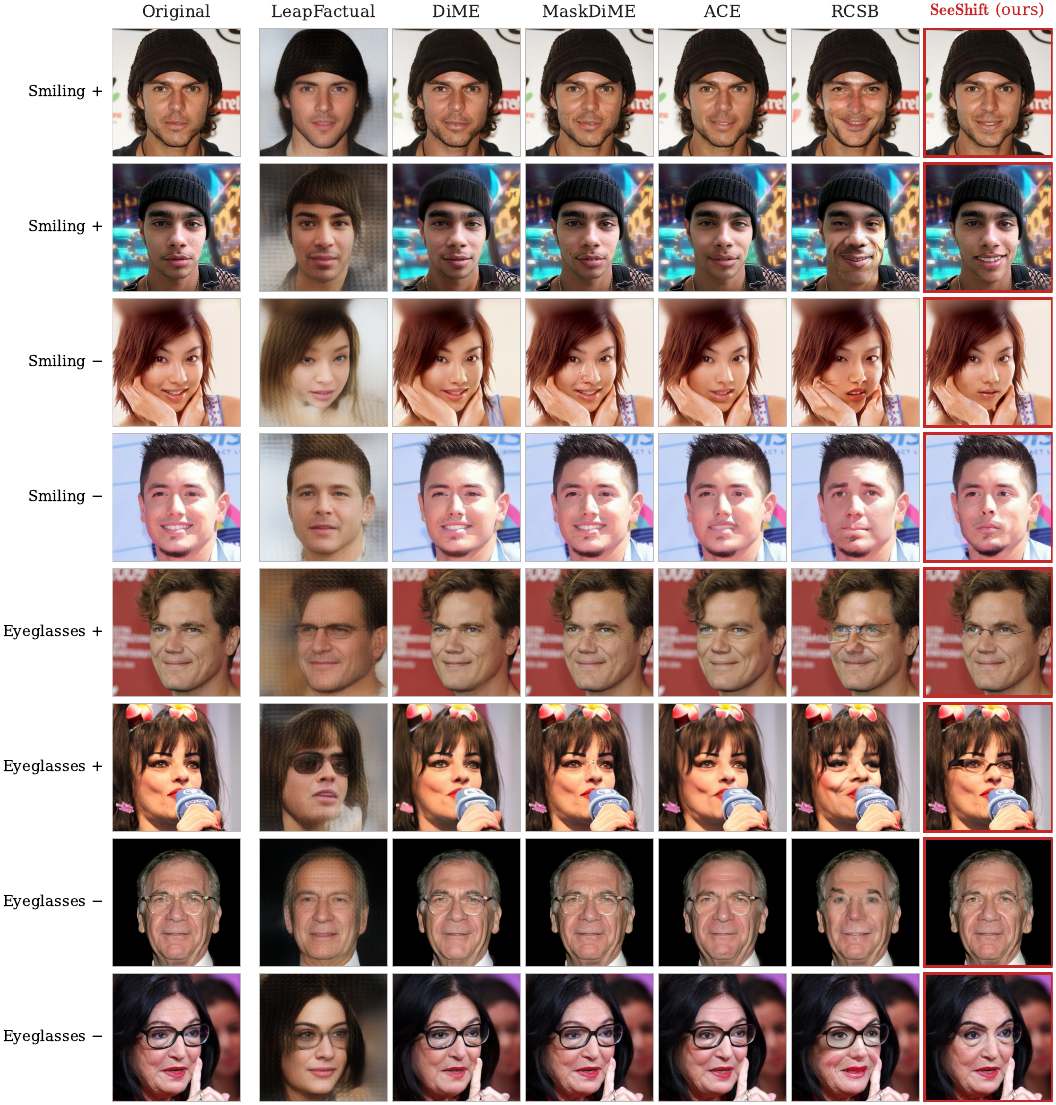}
\caption{\textbf{CelebA-HQ (part 1 of 2):} \emph{Smiling} and \emph{Eyeglasses},
add ($+$) and remove ($-$), two inputs each. All images at their native
$256\times256$ resolution.}
  \label{fig:gal_celebahq}
\end{figure*}

\begin{figure*}[p]
  \centering
  \includegraphics[width=\textwidth,height=0.88\textheight,keepaspectratio]{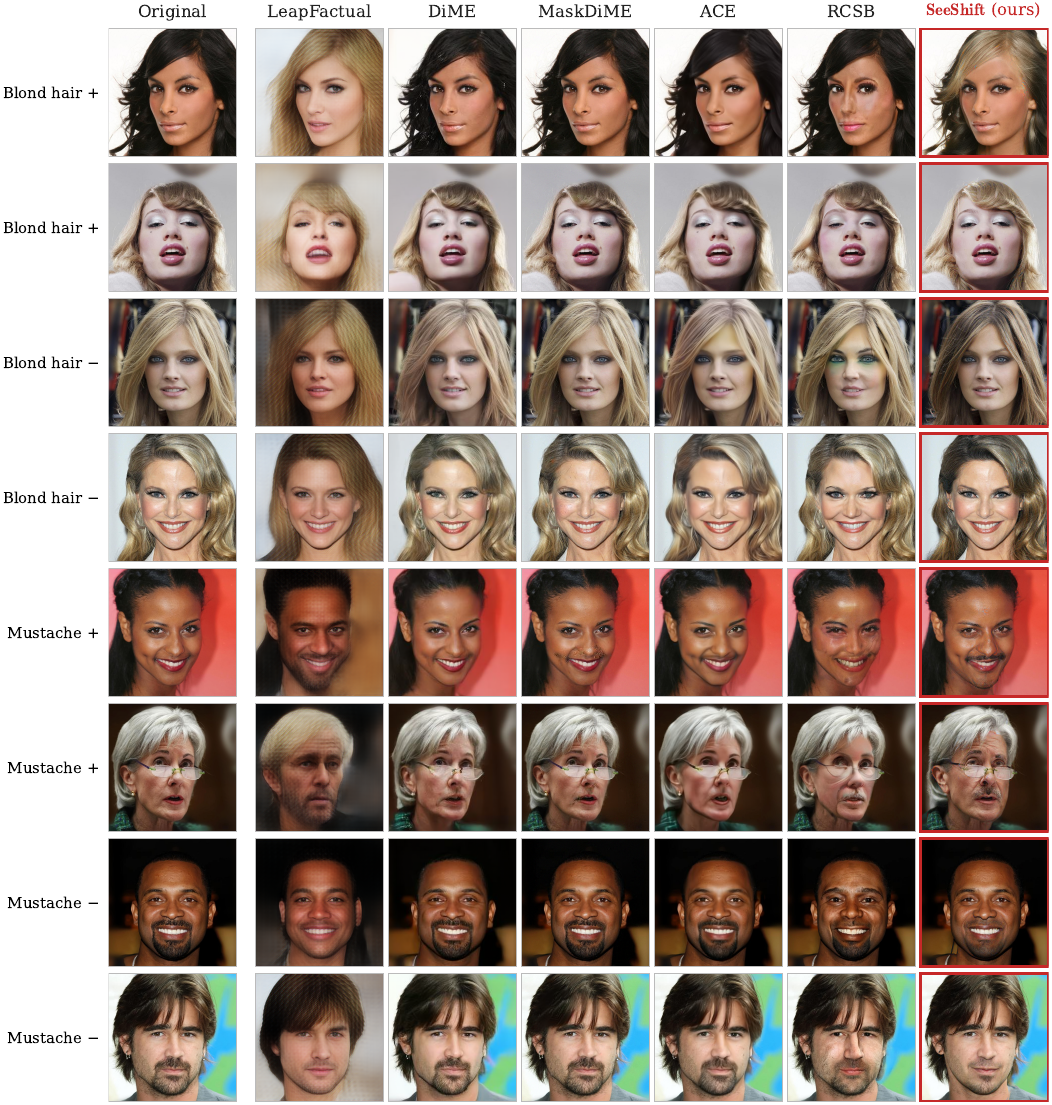}
\caption{\textbf{CelebA-HQ (part 2 of 2):} \emph{Blond hair} and \emph{Mustache},
add ($+$) and remove ($-$), two inputs each. All images at their native
$256\times256$ resolution.}
  \label{fig:gal_celebahq2}
\end{figure*}

\begin{figure*}[p]
  \centering
  \includegraphics[width=\textwidth,height=0.88\textheight,keepaspectratio]{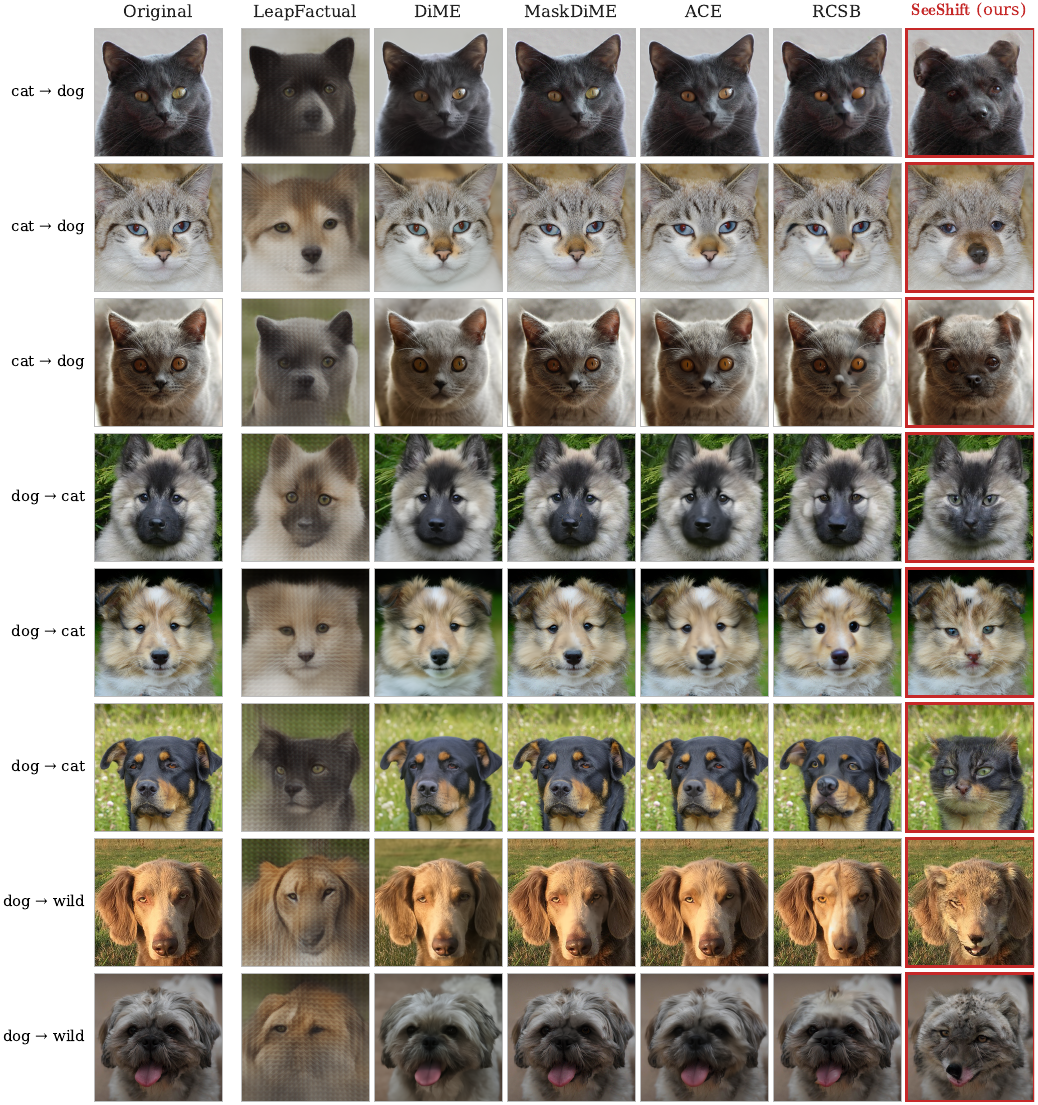}
\caption{\textbf{AFHQ (part 1 of 2):} cat$\leftrightarrow$dog, both directions
(three inputs each), and dog$\to$wild (two inputs).}
  \label{fig:gal_afhq}
\end{figure*}

\begin{figure*}[p]
  \centering
  \includegraphics[width=\textwidth,height=0.88\textheight,keepaspectratio]{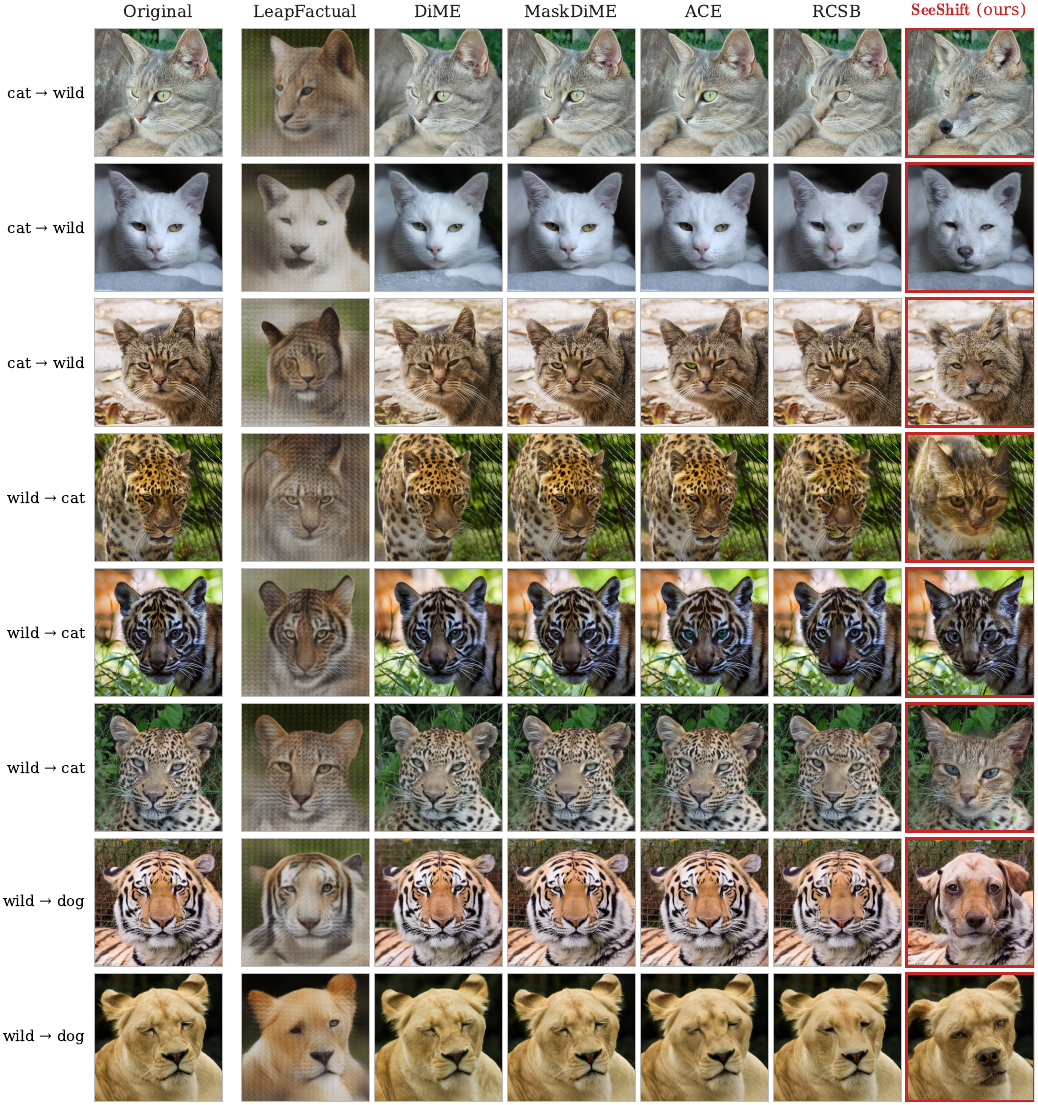}
\caption{\textbf{AFHQ (part 2 of 2):} cat$\leftrightarrow$wild, both directions
(three inputs each), and wild$\to$dog (two inputs).}
  \label{fig:gal_afhq2}
\end{figure*}

\begin{figure*}[p]
  \centering
  \includegraphics[width=\textwidth,height=0.88\textheight,keepaspectratio]{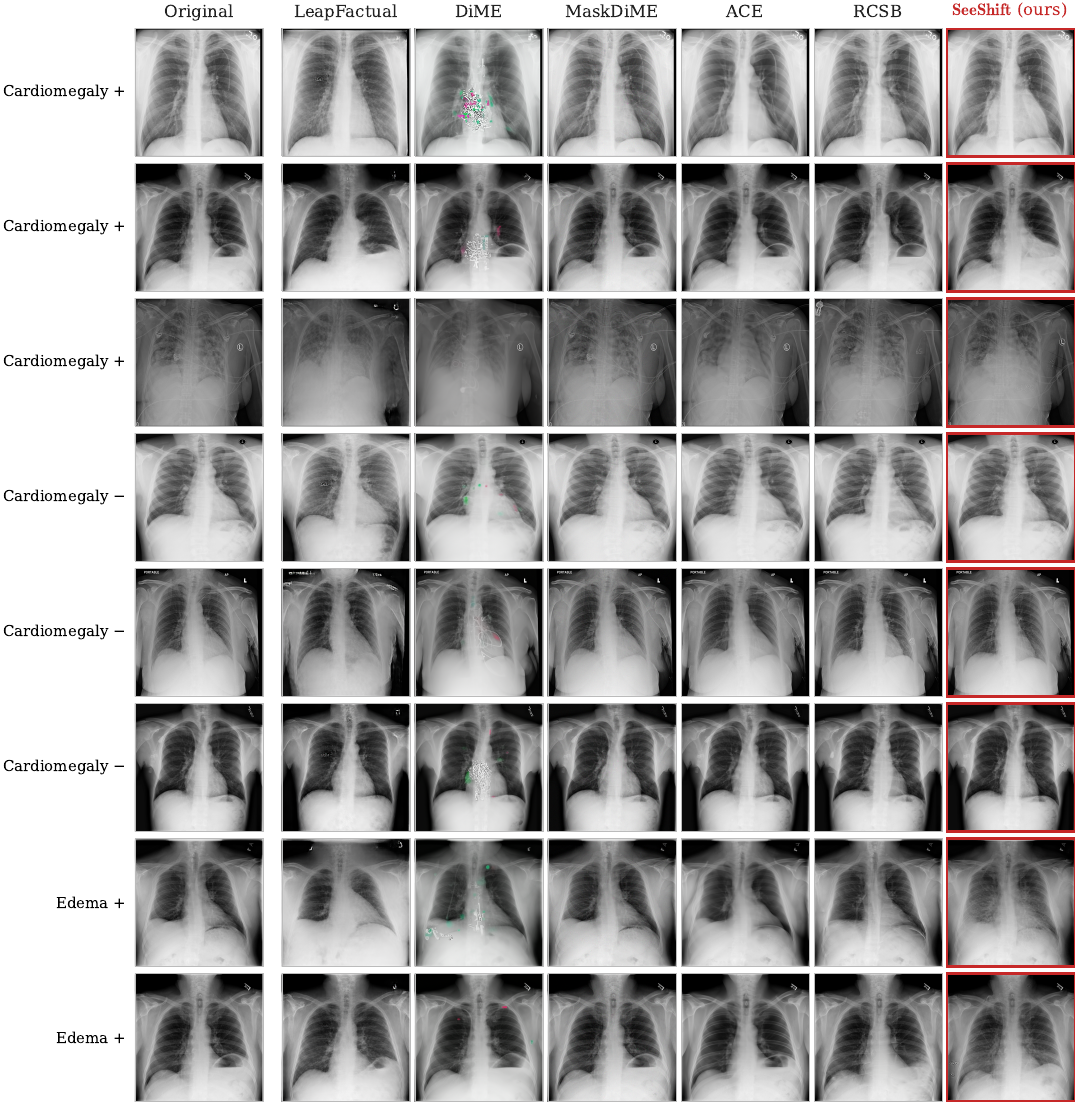}
\caption{\textbf{NIH ChestX-ray14 (part 1 of 2):} \emph{Cardiomegaly}, add ($+$)
and remove ($-$) (three inputs each), and \emph{Edema}, add (two inputs).}
  \label{fig:gal_nih}
\end{figure*}

\begin{figure*}[p]
  \centering
  \includegraphics[width=\textwidth,height=0.88\textheight,keepaspectratio]{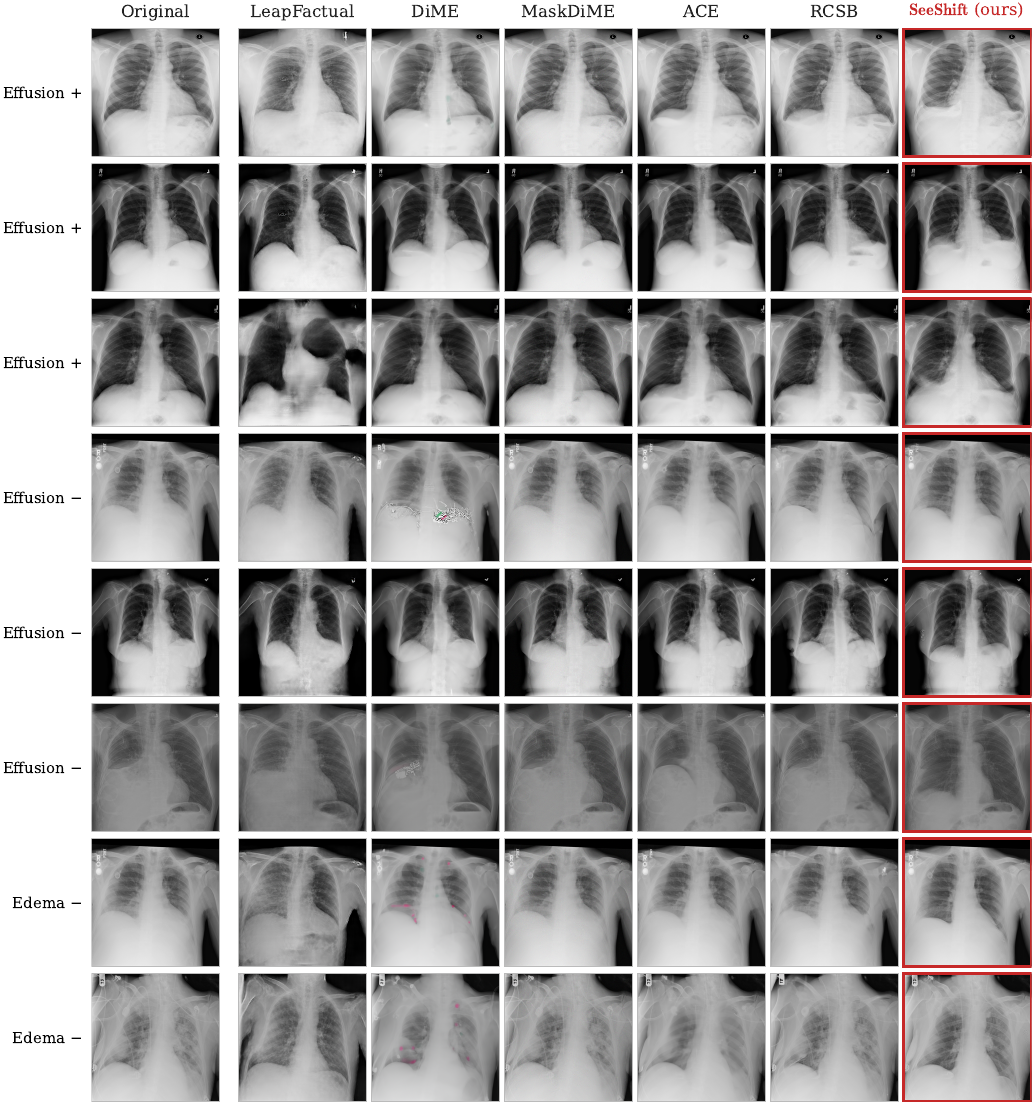}
  \caption{\textbf{NIH ChestX-ray14 (part 2 of 2):} \emph{Effusion}, add ($+$) and
remove ($-$) (three inputs each), and \emph{Edema}, remove (two inputs).}
  \label{fig:gal_nih2}
\end{figure*}

Figures~\ref{fig:gal_celebahq}--\ref{fig:gal_nih2} show the counterfactuals of all methods for two to three inputs per task and
direction ($+$/$-$: add/remove). Each row shows the input, followed by the counterfactuals of the
five baselines and of \ours{}, at their native resolution of $256\times256$ pixels. All rows
show inputs drawn at random (with a fixed seed) from the shared test selection (Sec.~\ref{sec:experiments}) among
the images for which all methods produced an output. The galleries therefore illustrate typical
edits rather than measure quality; the quantitative comparison over all test images is given in
Table~\ref{tab:main} and Appendix~\ref{app:results}.

\paragraph{CelebA-HQ (Fig.~\ref{fig:gal_celebahq} and Fig.~\ref{fig:gal_celebahq2}).}
The galleries show the failure modes behind the numbers of Table~\ref{tab:main}. LeapFactual
re-renders the whole face from its latent code, so the identity, the background and the
fine texture change together with the attribute. DiME, MaskDiME and ACE often leave the image
almost unchanged or add faint, local textures. These suffice to flip the explained classifier
but are not recognised by the oracle (Oracle 6--47\% per task). RCSB makes a visible change
inside its inpainting region, but it frequently alters the skin tone and texture of the whole
face. \ours{} changes the requested attribute, \eg{} the mouth for \emph{Smiling} or a pair of
glasses for \emph{Eyeglasses}, and keeps the identity, the pose and the background.

\paragraph{AFHQ (Fig.~\ref{fig:gal_afhq} and Fig.~\ref{fig:gal_afhq2}).}
Changing the species requires a global edit. The gradient-guided baselines rarely make it: they
flip the classifier on at most 22\% of the images, and their outputs mostly look like the input.
RCSB changes the fur and face inside its region, but the animal usually keeps its species, which
is why the oracle confirms only 7\% of its counterfactuals. LeapFactual produces animals of the
target species, but they are new animals with a different pose and background. \ours{} changes
the species while keeping the pose, the framing and the background of the input.

\paragraph{NIH ChestX-ray14 (Fig.~\ref{fig:gal_nih} and Fig.~\ref{fig:gal_nih2}).}
The changes are subtle at $256\times256$ and best seen by zooming in. For \emph{Cardiomegaly} the
relevant region is the cardiac silhouette, for \emph{Effusion} the costophrenic angles and lung
bases, and for \emph{Edema} the lung fields. In the physician study on the same three tasks
(Appendix~\ref{app:expert}), the raters judged the requested change achieved (score $\ge4$)
for 73\% of the counterfactuals of \ours{} and for at most 17\% of those of any baseline.

\FloatBarrier
\section{\ours{}: implementation details}
\label{app:impl}

All settings below are identical across datasets, tasks and directions; no hyper-parameter
was tuned per task. Table~\ref{tab:hparams} summarises the architecture and training of every
component; the paragraphs below give the details.

\begin{table*}[t]
\centering
\caption{\textbf{Networks and hyper-parameters of \ours{}}, identical for all datasets, tasks
and directions. $z\in\R^{512}$: DiffAE semantic code; $h(x)\in\R^{2048}$: penultimate features
of the explained classifier; $a$: request embedding.}
\label{tab:hparams}
\small
\setlength{\tabcolsep}{6pt}
\renewcommand{\arraystretch}{1.15}
\begin{tabular}{@{}lll@{}}
\toprule
\textbf{Network} & \textbf{Architecture} & \textbf{Training} \\
\midrule
Explained classifier $f$ & binary ResNet-50, linear head, $256\times256$ & AdamW, lr $10^{-4}$, cosine; test AUROC $\ge$0.87 \\
Diffusion autoencoder & DiffAE-256, $z\in\R^{512}$, 100 DDIM steps & FFHQ checkpoint; fine-tuned on AFHQ, NIH \\
Bridge $B_\theta$ & residual MLP, width 512, 2 blocks, $\approx$4.6\,M param. & 12 epochs, batch 64, AdamW, lr $3\cdot10^{-4}$ \\
Request encoder & MLP $2048\to256\to256$ & jointly with $B_\theta$ \\
Surrogates $A_\phi$ ($\times3$) & residual MLP, width 512, 4 blocks, $\approx$11\,M param. & 15 epochs, then frozen \\
Flow prior $v_\psi$ & residual MLP, width 512, 4 blocks & flow matching, 40 epochs, batch 256 \\
\bottomrule
\end{tabular}

\vspace{6pt}
\begin{tabular}{@{}llll@{\hspace{28pt}}llll@{}}
\toprule
\multicolumn{4}{@{}l}{\textbf{Training objective} (Eq.~\ref{eq:loss})} &
\multicolumn{4}{l@{}}{\textbf{Inference}} \\
\midrule
training margin & $\mu$ & 3 & & inference margin & $m$ & 3 & \\
proximity & $\lambda_\mathrm{n}$ & 0.05 & & max.\ strength & $\alpha_{\max}$ & 2 & \\
prior (relative) & $\lambda_\mathrm{p}$ & 2 & & bisection steps & & 4 & \\
cycle & $\lambda_\mathrm{c}$ & 0.5 & & mask width & $\sigma$ & 6\,px & \\
null action & $\lambda_0$ & 0.01 & & mask strength / exponent & $\kappa,\gamma$ & 0.5, 2 & \\
prior time & $t$ & $\mathcal U(0.1,0.9)$ & & mask threshold & $q$ & 99th pct. & \\
\bottomrule
\end{tabular}
\end{table*}

\paragraph{Explained classifiers.}
For every task, the explained classifier is a binary ResNet-50 initialised from ImageNet with a
linear head, $f(x)=w^\top h(x)+b$, at $256\times256$; $h(x)\in\R^{2048}$ is its penultimate
(post-pooling) representation. All are trained with AdamW (learning rate $10^{-4}$, cosine
schedule) on the training split, with 10\% of it held out to select the epoch, and with a
class-balancing positive weight $(1-p)/p$. On NIH ChestX-ray14 we use mild random resized crops
and no horizontal flips, since they change the anatomy. We report the same measure for all
classifiers, the AUROC on the test split, since the findings on NIH ChestX-ray14 are rare
(2--12\% of the test images) and accuracy would be dominated by the negative class. It is above
0.97 for every CelebA attribute (0.979--0.997), above 0.99 for every AFHQ pair (0.9999--1.0) and
0.87--0.92 for the NIH ChestX-ray14 findings.

\paragraph{Diffusion autoencoder.}
On CelebA-HQ we use the official DiffAE trained on FFHQ-256~\cite{preechakul2022diffae}. On
AFHQ and NIH ChestX-ray14 we initialise from this checkpoint and fine-tune it on the training
split at $256\times256$ with the official training step ($\epsilon$-prediction loss, learning
rate $10^{-4}$, batch 8, EMA 0.9999); on AFHQ for 460k steps, on NIH ChestX-ray14 with the same
time budget. The semantic code $z\in\R^{512}$ is standardised with dataset statistics. The
stochastic code $x_T$ is obtained by DDIM inversion of $x$ conditioned on $z$, and rendering
$G(z;x)$ decodes $(x_T,z)$; both use 100 DDIM steps.
\paragraph{Bridge and request encoder.}
$B_\theta$ is a small residual MLP. Its inputs $z$, $h(x)$ and $a$ are each projected linearly to width 512, concatenated and projected to 512, followed by two residual blocks (LayerNorm, linear $512\to1024$, GELU, linear $1024\to512$),and a zero-initialised linear output layer ($\approx$4.6\,M parameters). The request encoder
$a=\mathrm{MLP}(s\cdot w/\lVert w\rVert)$, $2048\to256\to256$, is trained jointly with the
bridge; for the null action, $a$ is the zero vector.

\paragraph{Latent surrogates.}
Each surrogate $A_\phi:\R^{512}\to\R^{2048}$ is a residual MLP: a linear projection to width 512,
four residual blocks (LayerNorm, linear $512\to2048$, GELU, linear $2048\to512$) and a two-layer
head $512\to1024\to2048$ ($\approx$11\,M parameters). It is trained for 15 epochs on the
training split with $\lVert A_\phi(z)-h(x)\rVert^2+0.5\,(1-\cos(A_\phi(z),h(x)))$ and then
frozen. On validation images, the cosine similarity to $h(x)$ is 0.88--0.93. We train three
surrogates with different seeds. One provides the training signal $\tilde f$; the other two
only monitor whether the bridge exploits weaknesses of the first one and take no part in
checkpoint selection.

\paragraph{Flow prior.}
The plausibility term uses an unconditional flow-matching model $v_\psi$ on the standardised
codes of the training images. It is a residual MLP with the same blocks as the surrogate (width
512, four blocks); a sinusoidal embedding of $t$, passed through a two-layer MLP, is added
after the input projection. It is trained for 40 epochs (batch 256,
AdamW, one-cycle schedule, peak learning rate $3\cdot10^{-4}$) on
$\lVert v_\psi((1-t)\epsilon+tz,t)-(z-\epsilon)\rVert^2$, $t\sim\mathcal U(0,1)$. In the
objective, $R(\cdot)$ is this loss under the frozen $v_\psi$; the relative term
$[R(\hat z)-R(z)]_+$ uses one pair $(t,\epsilon)$ per sample, $t\sim\mathcal U(0.1,0.9)$, shared
by $\hat z$ and $z$, so that the noise of the estimate largely cancels.

\paragraph{Training.}
The bridge is trained on cached pairs $(h(x),E(x))$ of the training images for 12 epochs with
batch size 64, AdamW and learning rate $3\cdot10^{-4}$, and we keep the last checkpoint. One
bridge per classifier serves both directions. Since training only touches cached vectors, the
surrogates, the flow prior and the bridge of one classifier train together in about 5 minutes
on one A100, after a single pass of the DiffAE encoder
and of the classifier over the training set.

\paragraph{Inference.}
The strength $\alpha$ is found by bisection with 4 steps on $(0,\alpha_{\max}]$; a sample is
reported as invalid if $s\cdot f(x'_{\alpha_{\max}})\le m$. The edit mask (Eq.~\ref{eq:mask}) uses a
Gaussian of width $\sigma=6$\,px, the per-image 99th percentile $q(d)$, $\kappa=0.5$ and
$\gamma=2$. A counterfactual takes one forward pass of the bridge, one DDIM inversion,
two renderings for the mask and the reference $\mathcal{G}(z;x)$, and one
rendering per bisection step (six in total), about 9\,s per image on one A100
(Table~\ref{tab:time}), almost all of it in the DiffAE.

\FloatBarrier
\section{Experimental setup: evaluation protocol and metrics}
\label{app:metrics}

\begin{table*}[t]
\centering
\caption{\textbf{Metrics.} $x_i$: test image, $x'_i$: its counterfactual, $i=1,\dots,N$; $s\in\{\pm1\}$: direction; $f$: explained classifier (logit), $\mathbb 1[\cdot]$: indicator, $o_1, o_2$: oracles. }
\label{tab:metrics}
\footnotesize
\renewcommand{\arraystretch}{1.35}
\begin{tabular}{@{}p{1.7cm}p{6.2cm}p{8.6cm}@{}}
\toprule
\textbf{Metric} & \textbf{Description} & \textbf{Definition} \\
\midrule
FR $\uparrow$ & Flip rate: share of counterfactuals that the explained classifier assigns to the target class. & $\displaystyle \mathrm{FR}=\frac{100}{N}\sum_i \mathbb 1\big[s\,f(x'_i)>0\big]$ \\
Oracle $\uparrow$ & Share of counterfactuals that at least one of the two independent oracles
$o_1, o_2$ assigns to the target class, whether or not $f$ flips. & $\displaystyle \mathrm{Oracle} = \frac{100}{N}\sum_i
\mathbb{1}\!\left[o_1(x'_i)=\text{target} \,\lor\, o_2(x'_i)=\text{target}\right]$ \\
AUC$_\mathrm{DP}$ $\uparrow$ & Validity under diffusion purification of increasing strength; normalised area under the curve (trapezoidal rule over six points, $k=0$ unperturbed). & $\displaystyle \mathrm{AUC}_T=\frac{100}{5}\sum_{k=0}^{4}\frac{v_T(k)+v_T(k+1)}{2},\quad v_T(k)=\frac1N\sum_i\mathbb 1\big[s\,f(T_k(x'_i))>0\big]$, with $T$ = purification \\
AUC$_\mathrm{rob}$ $\uparrow$ & Mean of the same area over the five transformation families. & $\displaystyle \mathrm{AUC}_\mathrm{rob}=\frac15\sum_{T}\mathrm{AUC}_T$ \\
COUT $\uparrow$ & Counterfactual transition~\cite{khorram2022cycle}: do the changed pixels move $f$? Changed pixels are pasted into $x$ (insertion) or removed from $x'$ (deletion) in order of decreasing change $d=\frac13\sum_c|x'_c-x_c|$; $M_k$ masks the top $k/20$ of the pixels, $p=\sigma(s f)$. Range $[-1,1]$. & $\displaystyle \mathrm{COUT}=\frac{1}{21}\sum_{k=0}^{20}\Big[p\big((1{-}M_k)\odot x+M_k\odot x'\big)-p\big((1{-}M_k)\odot x'+M_k\odot x\big)\Big]$, averaged over $i$ \\
LPIPS $\downarrow$ & Perceptual distance to the input (AlexNet~\cite{zhang2018lpips}; grey-scale images replicated to three channels). & $\displaystyle \mathrm{LPIPS}=\frac1N\sum_i \mathrm{LPIPS}_\mathrm{alex}(x_i,x'_i)$ \\
CMMD $\downarrow$ & Distribution shift between counterfactuals and source images~\cite{jayasumana2024cmmd}: MMD of unit-norm CLIP ViT-L/14@336 embeddings $e_i=e(x_i)$, $e'_i=e(x'_i)$, Gaussian kernel $k$ with $\sigma=10$, unbiased estimator; can be slightly negative. & $\displaystyle 10^3\Big[\tfrac{1}{N(N-1)}\!\sum_{i\neq j}\!k(e'_i,e'_j)+\tfrac{1}{N(N-1)}\!\sum_{i\neq j}\!k(e_i,e_j)-\tfrac{2}{N^2}\!\sum_{i,j}\!k(e'_i,e_j)\Big]$ \\
\bottomrule
\end{tabular}
\end{table*}

\paragraph{Test images and notation.}
For every task and direction we draw a random permutation of the test split once and keep the
first 500 images that the explained classifier assigns to the source class. All methods and references use the same images. Let $x_i$,
$i=1,\dots,N$, be these images, $x'_i$ their counterfactuals and $s\in\{+1,-1\}$ the direction
(adding or removing the class). The explained classifier $f$ outputs a logit, and $x'$ is
assigned to the target class if its \emph{margin} $s\,f(x')$ is positive. Every metric
(Table~\ref{tab:metrics}) is computed per task and direction; the two directions are averaged,
and Table~\ref{tab:main} reports mean $\pm$ std over the tasks of a dataset.

\paragraph{References.}
The \emph{PGD attack}~\cite{madry2018towards} ($\ell_\infty$, $\varepsilon=8/255$, step
$0.5/255$, at most 100 iterations, stopped once $s\,f(x')>0.1$) flips $f$ with an invisible
change; a metric that rewards it rewards an attack. The \emph{nearest real target image} is, for every $x_i$, the LPIPS-nearest
image among the 500 test images of the opposite direction, \ie, test images
that $f$ assigns to the target class. It shows what a genuine image of the target class scores
and is not an upper bound (Appendix~\ref{app:cfaa}).

\paragraph{Oracles.}
Oracle validity uses two independent classifiers that
never take part in generation. On CelebA-HQ these are the attribute oracle
released with DiME~\cite{jeanneret2022dime} and a DenseNet-121, on AFHQ and NIH ChestX-ray14 two DenseNet-121
trained with different seeds on the same training split. A counterfactual is confirmed if at least one of them assigns
it to the target class.  Two
independent classifiers disagree even on real images, so Oracle stays below 100\% for real
target images on CelebA-HQ (84\%) and NIH ChestX-ray14 (72\%) and reaches 100\% only on AFHQ
(Table~\ref{tab:main}).

\FloatBarrier
\section{Experimental setup: baselines}
\label{app:baselines}

All baselines explain the same binary ResNet-50 as \ours{}, on the same test images
(Sec.~\ref{sec:experiments}), at $256\times256$. We run the authors' code and keep their hyper-parameters unless stated
otherwise below.

\paragraph{Generative models.}
DiME, MaskDiME and ACE share one unconditional DDPM per dataset: the public
\texttt{ddpm-ema-celebahq-256} on CelebA-HQ, and on AFHQ and NIH ChestX-ray14 the OpenAI ImageNet
$256\times256$ model~\cite{dhariwal2021diffusion} fine-tuned on the training split for 187k steps.
RCSB uses the authors' I2SB inpainter~\cite{liu2023i2sb} on CelebA-HQ; on the other datasets we
fine-tune their ImageNet inpainter for 190k steps with the same network and free-form masks
(20--30\% of the image). LeapFactual trains its own autoencoder and a conditional flow per task
(see below).

\begin{table*}[t]
\centering
\caption{\textbf{LeapFactual with a larger latent.} Latent size of the original paper (64, used in Table~\ref{tab:main}) and a 512-dimensional latent, which reconstructs $256\times256$ images better. Standard setting, mean over tasks.}
\label{tab:leap512}
\footnotesize
\setlength{\tabcolsep}{3pt}
\begin{tabular}{lccccccc}
\toprule
\textbf{Method} & \textbf{FR $\uparrow$} & \textbf{COUT $\uparrow$} & \textbf{Oracle $\uparrow$} & \textbf{AUC$_\mathrm{rob}$ $\uparrow$} & \textbf{AUC$_\mathrm{DP}$ $\uparrow$} & \textbf{LPIPS $\downarrow$} & \textbf{CMMD $\downarrow$} \\
\midrule
\multicolumn{8}{c}{\textit{CelebA-HQ}} \\
\midrule
LeapFactual (latent 64, original) & \textbf{100.0} & 0.268 & \underline{62.9} & \underline{74.5} & \underline{66.1} & 0.326 & 4.174 \\
LeapFactual (latent 512) & \textbf{100.0} & \underline{0.331} & 56.1 & 69.3 & 60.1 & \underline{0.235} & \underline{3.864} \\
\ours{} & \underline{98.6} & \textbf{0.774} & \textbf{76.2} & \textbf{91.5} & \textbf{82.4} & \textbf{0.058} & \textbf{0.459} \\
\midrule
\multicolumn{8}{c}{\textit{AFHQ}} \\
\midrule
LeapFactual (latent 64, original) & \underline{99.6} & 0.124 & \underline{65.0} & \underline{67.6} & 60.6 & 0.481 & 3.918 \\
LeapFactual (latent 512) & \textbf{100.0} & \underline{0.227} & 64.0 & 67.2 & \underline{61.8} & \underline{0.388} & \underline{3.640} \\
\ours{} & 94.3 & \textbf{0.625} & \textbf{95.8} & \textbf{91.3} & \textbf{81.9} & \textbf{0.196} & \textbf{1.377} \\
\midrule
\multicolumn{8}{c}{\textit{NIH ChestX-ray14}} \\
\midrule
LeapFactual (latent 64, original) & \underline{64.2} & \underline{0.110} & \underline{44.8} & \underline{46.2} & \underline{44.1} & 0.230 & 0.543 \\
LeapFactual (latent 512) & 29.3 & 0.057 & 30.2 & 28.0 & 26.8 & \underline{0.143} & \underline{0.308} \\
\ours{} & \textbf{95.3} & \textbf{0.483} & \textbf{90.4} & \textbf{89.4} & \textbf{93.1} & \textbf{0.087} & \textbf{0.041} \\
\bottomrule
\end{tabular}
\end{table*}

\paragraph{DiME and MaskDiME.}
As in the authors' CelebA-HQ scripts: noising to step 60 of the respaced chain, guidance scales
$\{8,10,15\}$ (the next one is tried if the decision does not flip), $\ell_1$ weight 0.05,
perceptual weight 30, guidance on logits. MaskDiME uses its one-step estimate of the clean image
and an adaptive mask (top-$k$ ratio 0.05, blur kernel 5, $\sigma=3$).

\paragraph{ACE.}
The authors' joint classifier--DDPM model, PGD attack, filtering and mask generation with their
CelebA-HQ hyper-parameters (50 PGD iterations, $\ell_1$ weight $10^{-3}$, 25 respaced steps,
inpainting threshold 0.15, dilation 15); class-to-class tasks (AFHQ) use 100 iterations, as in
their ImageNet script. Two adaptations were necessary. With a mean-reduced BCE and a sum-reduced
$\ell_1$ term, a batch larger than the authors' batch size of 1 silently strengthens the distance
term (on CelebA-HQ the flip rate dropped from 1.00 to 0.20), so we sum the BCE over the batch. For
the $256\times256$ ADM prior we use their checkpointing mode with bfloat16 to fit into 40\,GB.

\paragraph{RCSB.}
The authors' configuration (\texttt{celebahq\_cava\_target\_to\_guide}) on every dataset; only the
inpainter changes. The edit region is the top 30\% of the image in an Integrated Gradients map of
the explained classifier ($16\times16$\,px cells). Inside it, the inpainter (100 steps from step
700) is guided by the classifier with scale 1.5; two inpaintings are drawn per image and selected
as in the authors' code. Outside the region the counterfactual equals the input.

\paragraph{LeapFactual.}
We follow the original setting on Galaxy10, the only one in which the method explains real
images, with the authors' code: a WAE-MMD autoencoder (latent 64), an MLP conditional
flow-matching model conditioned on the classifier's prediction, and \emph{progressive leap}
sampling with their parameters. Four deviations are forced by the protocol: resolution
$256\times256$ instead of $128\times128$ (same architecture), our training splits, our binary
classifier (for AFHQ the flow is trained on the two classes of the pair only), and the same
number of training steps as on Galaxy10 (37.4k for the autoencoder, 6.5k for the flow).
At $256\times256$ the 64-dimensional latent reconstructs the input only approximately (about
17\,dB PSNR on CelebA-HQ, 14\,dB on AFHQ). A variant with a 512-dimensional latent
(Table~\ref{tab:leap512}) stays closer to the input (LPIPS 0.235 vs.\ 0.326 on CelebA-HQ) but is
not more valid, and on NIH ChestX-ray14 it flips the decision far less often (FR 29\% vs.\ 64\%),
so the main paper reports the original latent size.
\begin{table}[t]
  \centering\footnotesize
  \setlength{\tabcolsep}{4pt}
  \begin{tabular}{lccc}
    \toprule
    Method & CelebA-HQ & AFHQ & NIH \\
    \midrule
    DiME        & 28.5 & 201.2 & 68.7 \\
    MaskDiME    & 1.2  & 9.3   & 6.7 \\
    ACE         & 4.8  & 51.4  & 26.0 \\
    RCSB        & 27.4 & 27.5  & 27.5 \\
    LeapFactual & 0.8  & 0.8   & 1.8 \\
    \ours{}     & 9.4  & 9.2   & 9.2 \\
    \bottomrule
  \end{tabular}
  \caption{\textbf{Generation time} in seconds per counterfactual on one A100 (CelebA-HQ
  \emph{Smiling}, AFHQ cat$\to$dog, NIH \emph{Effusion}; \emph{add} direction). On CelebA-HQ the
  baselines use the public CelebA-HQ DDPM, on AFHQ and NIH our $256\times256$ ADM prior, which is
  slower per step.}
  \label{tab:time}
\end{table}
\paragraph{Computational cost.}
Table~\ref{tab:time} gives the generation time per counterfactual on one A100 (40\,GB), in steady
state and with the batch sizes of our runs. \ours{} takes about 9\,s per image on every dataset,
since its cost is set by the DiffAE, not by the classifier.
On AFHQ and NIH ChestX-ray14 this is comparable to MaskDiME and below DiME,
ACE and RCSB. On CelebA-HQ, where DiME, MaskDiME and ACE use the faster public
CelebA-HQ DDPM, MaskDiME (1.2\,s) and ACE (4.8\,s) are faster than SeeShift.
LeapFactual is the fastest everywhere but stays furthest from the input.

\FloatBarrier
\section{Results: standard setting without oracle filtering}
\label{app:results}

\begin{table*}[t]
\centering
\caption{\textbf{Comparison on three benchmarks in the standard setting.} As Table~\ref{tab:main}, but COUT, LPIPS and CMMD are computed over \emph{all} counterfactuals, whether or not they flip the explained classifier or are confirmed by the oracle (FR, Oracle and the AUCs are identical to Table~\ref{tab:main}). Mean $\pm$ std over the tasks of each dataset, each task averaged over both directions. FR, Oracle and AUCs in \%, CMMD$\times10^3$. \textbf{Best} and \underline{second-best} per dataset, references excluded.}
\label{tab:main_unfiltered}
\footnotesize
\setlength{\tabcolsep}{3pt}
\begin{tabular}{lccccccc}
\toprule
\textbf{Method} & \textbf{FR $\uparrow$} & \textbf{COUT $\uparrow$} & \textbf{Oracle $\uparrow$} & \textbf{AUC$_\mathrm{rob}$ $\uparrow$} & \textbf{AUC$_\mathrm{DP}$ $\uparrow$} & \textbf{LPIPS $\downarrow$} & \textbf{CMMD $\downarrow$} \\
\midrule
\multicolumn{8}{c}{\textit{CelebA-HQ}} \\
\midrule
\textit{Nearest real target image (ref.)} & 100.0 $\pm$ 0.0 & 0.254 $\pm$ 0.072 & 83.8 $\pm$ 15.1 & 96.9 $\pm$ 1.9 & 97.3 $\pm$ 1.8 & 0.432 $\pm$ 0.017 & 0.579 $\pm$ 0.229 \\
\textit{PGD attack (ref.)} & 100.0 $\pm$ 0.0 & 0.189 $\pm$ 0.113 & 17.0 $\pm$ 16.4 & 20.3 $\pm$ 5.1 & 13.8 $\pm$ 2.9 & 0.001 $\pm$ 0.000 & $-$0.048 $\pm$ 0.006 \\
\midrule
DiME & 73.5 $\pm$ 4.0 & 0.347 $\pm$ 0.069 & 27.7 $\pm$ 16.2 & 46.2 $\pm$ 8.8 & 29.6 $\pm$ 7.9 & 0.118 $\pm$ 0.007 & 0.628 $\pm$ 0.037 \\
MaskDiME & 91.9 $\pm$ 14.2 & 0.755 $\pm$ 0.162 & 29.5 $\pm$ 12.6 & 52.5 $\pm$ 18.2 & 29.4 $\pm$ 11.4 & \textbf{0.013 $\pm$ 0.002} & 0.588 $\pm$ 0.301 \\
ACE & 54.9 $\pm$ 22.7 & 0.346 $\pm$ 0.133 & 31.8 $\pm$ 18.4 & 43.4 $\pm$ 20.8 & 28.4 $\pm$ 14.3 & 0.065 $\pm$ 0.026 & \underline{0.465 $\pm$ 0.067} \\
RCSB & \textbf{100.0 $\pm$ 0.0} & \textbf{0.791 $\pm$ 0.049} & 56.4 $\pm$ 25.3 & \underline{83.4 $\pm$ 13.8} & 61.5 $\pm$ 25.0 & 0.059 $\pm$ 0.008 & 0.636 $\pm$ 0.088 \\
LeapFactual & \textbf{100.0 $\pm$ 0.0} & 0.268 $\pm$ 0.084 & \underline{62.9 $\pm$ 10.8} & 74.5 $\pm$ 6.8 & \underline{66.1 $\pm$ 7.1} & 0.326 $\pm$ 0.014 & 4.174 $\pm$ 0.258 \\
\ours{} & \underline{98.6 $\pm$ 0.8} & \underline{0.774 $\pm$ 0.075} & \textbf{76.2 $\pm$ 15.6} & \textbf{91.5 $\pm$ 6.5} & \textbf{82.4 $\pm$ 15.5} & \underline{0.058 $\pm$ 0.027} & \textbf{0.459 $\pm$ 0.246} \\
\midrule
\multicolumn{8}{c}{\textit{AFHQ}} \\
\midrule
\textit{Nearest real target image (ref.)} & 100.0 $\pm$ 0.0 & 0.256 $\pm$ 0.016 & 100.0 $\pm$ 0.0 & 98.3 $\pm$ 0.5 & 93.5 $\pm$ 2.1 & 0.552 $\pm$ 0.008 & 1.939 $\pm$ 0.400 \\
\textit{PGD attack (ref.)} & 100.0 $\pm$ 0.0 & 0.287 $\pm$ 0.008 & 0.0 $\pm$ 0.0 & 12.7 $\pm$ 1.0 & 16.6 $\pm$ 2.4 & 0.002 $\pm$ 0.000 & 0.011 $\pm$ 0.014 \\
\midrule
DiME & 5.4 $\pm$ 4.4 & 0.026 $\pm$ 0.018 & 0.8 $\pm$ 1.1 & 4.4 $\pm$ 2.6 & 8.3 $\pm$ 3.7 & 0.182 $\pm$ 0.001 & \underline{0.074 $\pm$ 0.019} \\
MaskDiME & 22.2 $\pm$ 8.2 & 0.180 $\pm$ 0.052 & 0.3 $\pm$ 0.4 & 8.3 $\pm$ 3.0 & 9.8 $\pm$ 3.1 & \textbf{0.014 $\pm$ 0.001} & 0.699 $\pm$ 0.121 \\
ACE & 11.5 $\pm$ 6.9 & 0.093 $\pm$ 0.046 & 1.7 $\pm$ 2.2 & 11.7 $\pm$ 6.1 & 14.4 $\pm$ 5.9 & \underline{0.057 $\pm$ 0.001} & \textbf{0.071 $\pm$ 0.022} \\
RCSB & \textbf{99.8 $\pm$ 0.0} & \textbf{0.725 $\pm$ 0.015} & 6.7 $\pm$ 6.6 & 50.6 $\pm$ 7.5 & 35.7 $\pm$ 7.0 & 0.081 $\pm$ 0.001 & 0.188 $\pm$ 0.038 \\
LeapFactual & \underline{99.6 $\pm$ 0.4} & 0.124 $\pm$ 0.012 & \underline{65.0 $\pm$ 10.6} & \underline{67.6 $\pm$ 10.1} & \underline{60.6 $\pm$ 5.9} & 0.481 $\pm$ 0.001 & 3.918 $\pm$ 0.159 \\
\ours{} & 94.3 $\pm$ 1.2 & \underline{0.625 $\pm$ 0.022} & \textbf{95.8 $\pm$ 1.3} & \textbf{91.3 $\pm$ 2.1} & \textbf{81.9 $\pm$ 4.1} & 0.196 $\pm$ 0.009 & 1.377 $\pm$ 0.234 \\
\midrule
\multicolumn{8}{c}{\textit{NIH ChestX-ray14}} \\
\midrule
\textit{Nearest real target image (ref.)} & 100.0 $\pm$ 0.0 & 0.130 $\pm$ 0.049 & 72.3 $\pm$ 6.3 & 74.0 $\pm$ 9.7 & 74.3 $\pm$ 6.1 & 0.299 $\pm$ 0.013 & 0.036 $\pm$ 0.040 \\
\textit{PGD attack (ref.)} & 100.0 $\pm$ 0.0 & 0.037 $\pm$ 0.059 & 25.1 $\pm$ 5.7 & 41.0 $\pm$ 1.0 & 26.9 $\pm$ 0.6 & 0.007 $\pm$ 0.002 & 0.053 $\pm$ 0.002 \\
\midrule
DiME & 93.3 $\pm$ 6.1 & 0.311 $\pm$ 0.023 & 43.0 $\pm$ 5.9 & 57.0 $\pm$ 4.8 & 44.7 $\pm$ 6.1 & 0.181 $\pm$ 0.010 & 0.651 $\pm$ 0.264 \\
MaskDiME & 56.7 $\pm$ 20.5 & 0.198 $\pm$ 0.091 & 23.0 $\pm$ 3.8 & 32.2 $\pm$ 4.5 & 22.9 $\pm$ 2.8 & \textbf{0.025 $\pm$ 0.002} & 0.193 $\pm$ 0.008 \\
ACE & 69.0 $\pm$ 21.5 & 0.344 $\pm$ 0.101 & 43.7 $\pm$ 9.6 & 62.3 $\pm$ 16.8 & 56.6 $\pm$ 14.3 & \underline{0.054 $\pm$ 0.016} & \underline{0.034 $\pm$ 0.008} \\
RCSB & \textbf{99.8 $\pm$ 0.4} & \textbf{0.651 $\pm$ 0.024} & \underline{65.2 $\pm$ 23.4} & \underline{82.1 $\pm$ 11.4} & \underline{68.9 $\pm$ 13.7} & 0.061 $\pm$ 0.003 & \textbf{0.004 $\pm$ 0.002} \\
LeapFactual & 64.2 $\pm$ 10.3 & 0.110 $\pm$ 0.038 & 44.8 $\pm$ 2.4 & 46.2 $\pm$ 4.5 & 44.1 $\pm$ 5.0 & 0.230 $\pm$ 0.024 & 0.543 $\pm$ 0.077 \\
\ours{} & \underline{95.3 $\pm$ 3.8} & \underline{0.483 $\pm$ 0.140} & \textbf{90.4 $\pm$ 5.1} & \textbf{89.4 $\pm$ 4.8} & \textbf{93.1 $\pm$ 4.1} & 0.087 $\pm$ 0.039 & 0.041 $\pm$ 0.045 \\
\bottomrule
\end{tabular}
\end{table*}

\paragraph{Standard setting.}
In Table~\ref{tab:main}, COUT, LPIPS and CMMD are computed only on counterfactuals that flip
the explained classifier and are confirmed by the oracle. Otherwise they would reward changes
too small to be recognised beyond the classifier (Sec.~\ref{sec:cfaa}).
Table~\ref{tab:main_unfiltered} reports the standard setting, in which these three metrics are
computed over all counterfactuals. FR, Oracle and the AUCs do not depend on the filter and are
unchanged. The conclusions do not change. Without the filter, methods that often leave the
image almost untouched gain on proximity and realism. On AFHQ, for example, DiME and ACE obtain
the lowest CMMD (0.07), because most of their outputs are nearly identical to the input. Yet
they flip the explained classifier on only 5\% and 12\% of the images. Ranking such methods by
proximity or realism is exactly the failure mode discussed in Sec.~\ref{sec:cfaa}. The values
of \ours{} change little between the two settings, because most of its counterfactuals pass the
filter (Oracle 76--96\%).

\FloatBarrier
\section{Results: ablations}
\label{app:ablations}

\begin{figure*}[t]
  \centering
  \includegraphics[width=\textwidth]{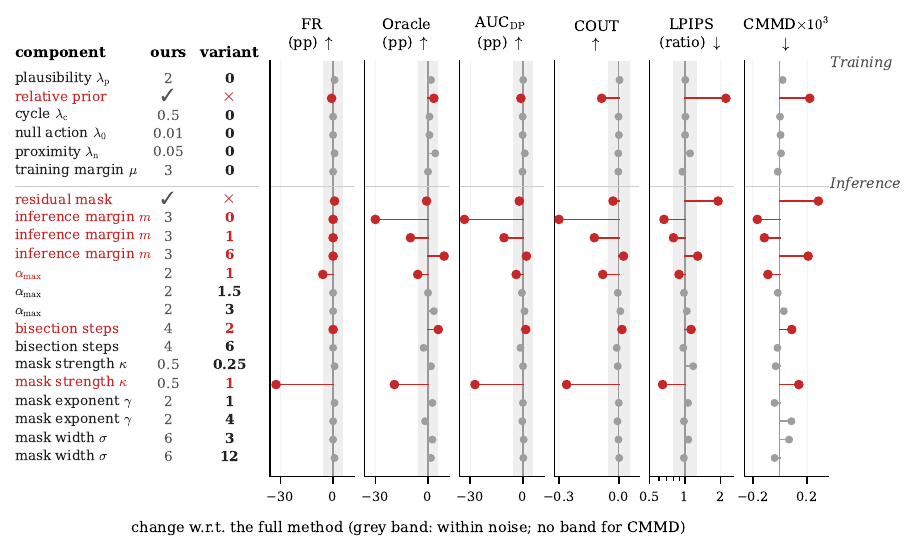}
  \caption{\textbf{Sensitivity of \ours{} to its components} (CelebA-HQ \emph{Smiling}). Each row
  changes one component of the full method; the left columns give its value in \ours{} and in the
  variant ($\checkmark$/$\times$: component used or not). Dots show the change with respect to the
  full method: FR, Oracle and AUC$_\mathrm{DP}$ in points, COUT and CMMD as differences, LPIPS as
  a ratio. Grey band: within 5 points, 0.05 COUT or 25\% LPIPS (noise level at 120
  counterfactuals); CMMD has no band. Variants leaving the band are shown in red.}
  \label{fig:abl_sensitivity}
\end{figure*}

Fig.~\ref{fig:abl_sensitivity} changes one component of \ours{} at a time on CelebA-HQ
\emph{Smiling} (60 images per direction) and shows how six metrics move with respect to the
full method. Training ablations retrain the bridge; inference ablations reuse the trained bridge.
With 120 counterfactuals per variant, a difference of 5 points corresponds to 6 images, so we
treat smaller changes as noise (grey band). The method is insensitive to the width and exponent
of the mask and to $\alpha_{\max}\ge1.5$. The largest effects come from the inference margin $m$,
the mask strength $\kappa$, the residual mask itself and the relative form of the prior;
Fig.~\ref{fig:ablations} in the main paper shows $m$ and $\kappa$ in detail.

\paragraph{Inference margin $m$ versus training margin $\mu$.}
The two margins play different roles. $\mu$ only shapes the edit that the bridge learns, whereas
$m$ sets how far beyond the decision boundary the \emph{rendered} counterfactual must be, and it
can be changed without retraining. Setting $\mu=0$ yields a weaker edit, which the bisection
compensates with a larger strength ($\bar\alpha=1.29$ instead of 1.02), so the results barely
change. Setting $m=0$, on the other hand, drops oracle validity from 87.5\% to 57.5\% and
AUC$_\mathrm{DP}$ from 97.9 to 64.6.

\paragraph{Training objective.}
Replacing the relative prior $[R(\hat z)-R(z)]_+$ by the absolute $R(\hat z)$ doubles LPIPS
(0.036$\to$0.079) and CMMD, since the absolute prior pulls every code towards the mean face.
Removing a single regularising term (plausibility, cycle consistency, null action or proximity)
keeps all metrics within the noise band on \emph{Smiling}, an attribute that is almost linear in
the semantic space. Part of the reason is the bisection on $\alpha$, which rescales the edit at
inference: without the proximity term, for instance, the bridge produces larger edits and the
bisection selects a smaller strength ($\bar\alpha$ 0.76 instead of 1.02), so the final distance
changes little.

\paragraph{Other tasks.}
\emph{Smiling} is the easiest case for the bridge: its edits are nearly constant across images
(mean cosine similarity to the mean edit: 0.94), whereas on AFHQ cat$\leftrightarrow$dog (0.89)
and NIH \emph{Effusion} (0.83) they vary more across inputs.
On \emph{Smiling}, replacing the bridge with the direction
of a linear probe trained on $z$ to predict $f$ (keeping bisection, margin and mask unchanged)
still reaches 96.7\% FR.
On \emph{Effusion} (50 images per direction), however, the same linear-probe baseline drops FR
from 93.0\% to 76.0\%, oracle validity from 92.0\% to 72.0\%, and AUC$_\mathrm{DP}$ from 88.3 to 75.8.

\paragraph{Inference.}
Without the residual mask, LPIPS doubles and CMMD rises from 0.169 to 0.453, because the
reconstruction error and the diffuse changes of the decoder enter the counterfactual. The mask is
robust to its width $\sigma$ and exponent $\gamma$; $\kappa=1$ is too strict and suppresses part
of the edit (FR 66.7\%). A smaller $\alpha_{\max}=1$ leaves 7\% of the images unflipped, while
larger values change little. Fewer bisection steps overshoot the minimal strength, which raises
validity at the cost of distance.

\FloatBarrier
\section{Physician evaluation on chest X-rays: protocol and analysis}
\label{app:expert}

\paragraph{Raters.}
Two physicians, a radiologist and a cardiology resident, rated the counterfactuals
independently.

\begin{figure*}[h]
  \centering
  \includegraphics[width=\textwidth]{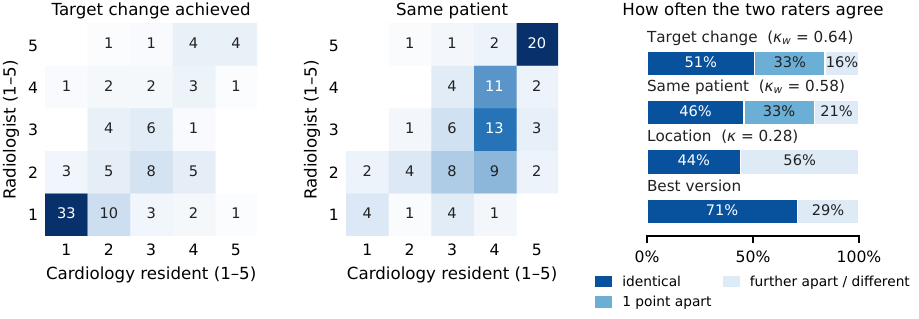}
  \caption{\textbf{Agreement between the two physicians} on the cases both rated. Left and
  middle: joint distribution of their 1--5 ratings, in \% of the rated versions (cells on the
  diagonal: identical scores). Right: share of versions (cases for the best version) on which the
  two answers are identical, one point apart, or further apart / different; Cohen's kappa is given
  next to each question.}
  \label{fig:expert_agreement}
\end{figure*}

\paragraph{Cases.}
We use three findings with a well-defined radiological appearance:
\emph{Cardiomegaly} (enlarged cardiac silhouette, cardiothoracic ratio
$>0.5$), \emph{Effusion} (blunted costophrenic angle, meniscus sign) and
\emph{Edema} (bilateral perihilar opacities, Kerley~B lines). For each
finding and direction we prepared 10 cases, a pool of 60 cases from 60
distinct patients. Cases are taken in order from the same random test
selection as in the automatic evaluation, without looking at any method's
output. For \emph{add}, the original is negative for all three explained
classifiers, preferring images labelled \emph{No Finding}. For
\emph{remove}, it is positive for the explained classifier, preferring
images with the corresponding NIH label. The cases were presented in a
fixed random order, the same for both raters, with findings and directions
interleaved. Rating a case takes up to 15 minutes (six versions, four
questions each), and within the time available the radiologist rated the
first 24 and the resident the first 28 cases of this order. The number of
rated cases was set by the raters' availability, not by the results. The
analysis therefore covers 28 distinct cases, 52 case ratings and 312 rated
versions. The 24 cases rated by both physicians are used for inter-rater
agreement (Fig.~\ref{fig:expert_agreement}).

\paragraph{Interface.}
For every case, the rater sees the original and the counterfactuals of all six methods side by side. The versions are labelled with letters assigned at random per case, and a toggle swaps each version with the original in place. No method names, difference maps or masks are shown, and the order of cases is the same for both raters. Images
are shown at the $256\times256$ resolution of the pipeline (upscaled ×2). Raters are told that this is a research rather than a diagnostic resolution, so subtle signs of edema may not be
visible.

\paragraph{Questions.}
The rater first states whether the finding is visible on the original, as a check of the NIH
label. Then, for every version, the rater answers four questions:
(i) whether the requested finding was added or removed (1--5);
(ii) whether the change is in the anatomically correct location (correct / partly correct /
wrong / no change);
(iii) which side effects occur (devices, annotations, bones, soft tissue, other findings,
global contrast, artefacts);
(iv) whether the image is a plausible radiograph of the same patient (1--5).
Finally, the rater selects the version that performs the task best with the
fewest side effects, or none of them if no version is acceptable.

\paragraph{Analysis.}
All results below are shares of the 312 rated versions or of the 52 case
ratings of both raters; means come with 95\%
confidence intervals from a bootstrap over cases (cases are resampled). We compare \ours{} with
every baseline using paired Wilcoxon signed-rank tests over cases, with Holm correction for the
five comparisons.

\begin{figure}[t]
  \centering
  \includegraphics[width=0.85\columnwidth]{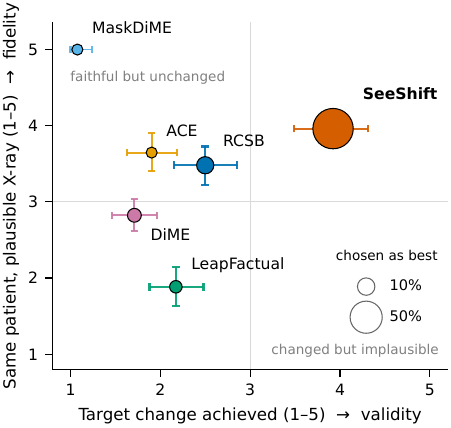}
  \caption{\textbf{Validity vs.\ fidelity as judged by physicians.} Mean rating of the requested
  change (x) and of ``same patient, plausible radiograph'' (y), with 95\% bootstrap CIs; marker
  area: share of cases in which the method was chosen as the best version.}
  \label{fig:expert_tradeoff}
\end{figure}

\paragraph{Validity and fidelity.}
Fig.~\ref{fig:expert_tradeoff} places every method by its mean rating of the requested change
and of fidelity to the patient. \ours{} is the only method in the upper-right quadrant. Raters
judged the requested change as achieved (score $\ge4$) for 73\% [57, 87] of its counterfactuals,
against 17\% for RCSB, 13\% for LeapFactual, 8\% for ACE, 6\% for DiME and 2\% for MaskDiME. The
requested change is rated higher for \ours{} than for every baseline.
\ours{} preserves patient fidelity better than DiME and LeapFactual and comparably to ACE and RCSB, trailing only MaskDiME which high fidelity comes from leaving the image virtually unchanged. The advantage holds for every finding and direction; the hardest task for \ours{} is \emph{add
Edema}, where subtle perihilar opacities are hard to see at $256\times256$.

\paragraph{Location of the change.}
Among all rated versions, the change of \ours{} is in the correct location in 56\% and in a
correct or partly correct location in 89\%, against 29\% and 73\% for RCSB, the next best
method. Restricted to versions in which a change is visible, 94\% of the changes of \ours{} are
correctly or partly correctly placed. \ours{} is best on \emph{Cardiomegaly} in both directions
and on \emph{add Effusion}. \emph{Add Edema} is the hardest
case for all methods: no method placed it fully correctly.

\begin{figure}[t]
  \centering
  \includegraphics[width=0.9\columnwidth]{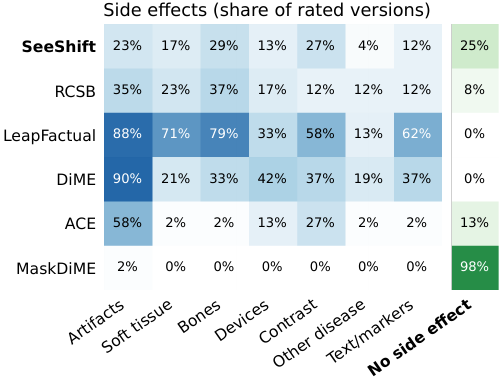}
  \caption{\textbf{Side effects} marked by the raters, as a share of rated versions. Last (green) column: share
  of versions with no side effect.}
  \label{fig:expert_side_effects}
\end{figure}

\paragraph{Side effects.}
Fig.~\ref{fig:expert_side_effects} shows which side effects the raters marked. \ours{} has the
highest share of versions with a visible change and no side effect (25\%, against 13\% for ACE,
8\% for RCSB and none for DiME and LeapFactual; for these methods every version without side
effects also shows a visible change, so these shares equal the green ``no side effect'' column of
the figure). MaskDiME has no side effect in 98\% of the versions only because it rarely changes the
image: a visible change without side effects occurs in 6\%. The most frequent side effects of
\ours{} are changes of
bone contours and of global contrast. DiME and LeapFactual introduce artefacts in most versions
(90\% and 88\%); LeapFactual also alters soft tissue, bones and annotations, consistent with its
low fidelity.

\begin{figure}[t]
  \centering
  \includegraphics[width=0.9\columnwidth]{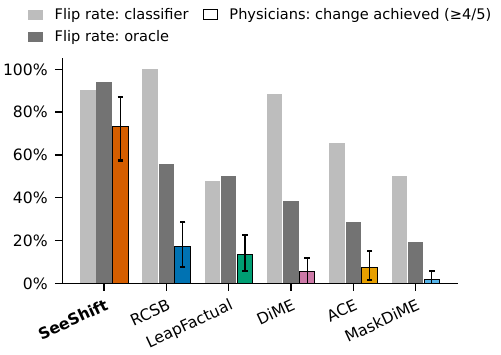}
  \caption{\textbf{Automatic validity versus physician judgement} on the rated chest X-ray
  counterfactuals. Grey: share of the rated counterfactuals that flip the explained classifier
  (light) and the oracle (dark). Coloured: share of versions on which a physician rated the target
  change as achieved ($\ge4$ on the 1--5 scale), with 95\% bootstrap confidence intervals over
  cases. Only for SeeShift are the automatic and the human validity of the same order.}
  \label{fig:expert_humans_vs_metrics}
\end{figure}

\paragraph{Physicians and automatic metrics.}
On the counterfactuals of the study (Fig.~\ref{fig:expert_humans_vs_metrics}) we compare the flip rate of the
explained classifier, the flip rate of the oracle and the share that the physicians rated as achieving the
change ($\ge4$).For \ours{} the three measures are of the same order (90\%, 94\% and 73\%),
whereas for the baselines the classifier flip rate exceeds the physicians'
rating by 35--83 points. For DiME, MaskDiME,
ACE and RCSB the oracle is much closer to the physicians than the explained classifier, though it
still overestimates them, which supports judging validity beyond the explained classifier
(Sec.~\ref{sec:cfaa}).

\paragraph{Best version.}
The raters were asked which version performs the task best with the fewest
side effects, with the option to choose none. Across the 52 case ratings
they chose SeeShift 43 times (83\%), RCSB 5 times (10\%), DiME twice (4\%)
and LeapFactual once (2\%); ACE and MaskDiME were never chosen. In one case
(2\%) the radiologist chose none of the versions, judging all of them
unacceptable. Both raters prefer SeeShift: it was chosen in 18 of the 24
cases of the radiologist (75\%) and in 25 of the 28 cases of the resident
(89\%).

\paragraph{Inter-rater agreement.}
We compare their answers for every rated version
(Fig.~\ref{fig:expert_agreement}): the share of versions on which both gave the identical answer,
the share on which their 1--5 ratings differ by at most one point, and Cohen's kappa. For the
1--5 scales we use quadratic weights ($\kappa_w$), so that a disagreement of one point counts much
less than one of four points.

\emph{Target change.} $\kappa_w=0.64$ [0.53, 0.74], substantial agreement. The physicians give the
identical score in 51\% of the versions and differ by at most one point
in 84\%. The largest cell of the joint distribution is ``1 / 1'' (33\% of the versions): both
agree that most baseline outputs show no change. The disagreements lie mostly between neighbouring
scores in the middle of the scale.

\emph{Same patient.} $\kappa_w=0.58$ [0.48, 0.68], moderate agreement, with 46\% identical scores
and 79\% within one point. Most of the disagreement is a systematic shift
rather than noise. The resident rates fidelity on average 0.5 points [0.3, 0.7] higher than the
radiologist, \eg{} ``4'' where the radiologist gives ``3'' or ``2'' (22\% of the versions).

\emph{Location.} $\kappa=0.28$ [0.22, 0.33], fair agreement, with 44\% identical answers. Here there are four unordered answers (correct, partly correct, wrong, no change), and
unweighted $\kappa$ counts ``correct'' vs.\ ``partly correct'' as a full disagreement. The raters
draw this line differently, but both rank \ours{} first (correct location in 46\% and 67\% of its
versions, against 21\% and 38\% for RCSB).

\emph{Best version.} The two raters chose the same best version in 71\% [50, 88] of the shared
cases. Since both choose \ours{} in most cases, this share mainly reflects their common
preference for \ours{}, and we do not report $\kappa$ for this question.

\end{document}